\documentclass[11pt]{article}

\usepackage[margin=1in]{geometry}
\usepackage[T1]{fontenc}
\usepackage{lmodern}
\usepackage{amsmath,amssymb}
\usepackage{graphicx}
\usepackage{booktabs}
\usepackage{array}
\usepackage{enumitem}
\usepackage{xurl}
\usepackage{xcolor}
\usepackage{caption}
\usepackage{subcaption}
\usepackage{pifont}
\usepackage[numbers,sort&compress]{natbib}
\usepackage{titlesec}
\usepackage{tikz}
\usetikzlibrary{positioning,arrows.meta,calc,fit,backgrounds,shapes.geometric}
\usepackage[colorlinks=true,linkcolor=blue!55!black,citecolor=blue!55!black,urlcolor=blue!55!black]{hyperref}
\hypersetup{
  pdftitle={Can Large Language Models Pilot UAVs? A Capability-Boundary Study},
  pdfauthor={Amara Dinesh Kumar, Naga Sai Priyanka Mallavolu, Amara Pavan Kumar},
  pdfsubject={A frozen capability-boundary benchmark for language models as UAV pilots},
  pdfkeywords={UAV control, large language models, capability boundary, embodied agents, latency-aware evaluation, quadrotor control, benchmark reproducibility}
}

\setlist{nosep,leftmargin=*}
\graphicspath{{figures/}}

\titleformat{\section}{\Large\scshape}{\thesection}{1em}{}
\titleformat{\subsection}{\large\scshape}{\thesubsection}{1em}{}
\titleformat{\subsubsection}{\normalsize\scshape}{\thesubsubsection}{1em}{}

\newcommand{\aerolab}{\textsc{AeroLab}}
\newcommand{\crazyflow}{\texttt{crazyflow}}
\newcommand{\code}[1]{\texttt{#1}}
\newcommand{\vel}{\code{VEL}}
\newcommand{\ms}{\,\text{ms}}
\newcommand{\hz}{\,\text{Hz}}

\title{\bfseries Can Large Language Models Pilot UAVs?\\ A Capability-Boundary Study}

\author{Amara Dinesh Kumar \and Naga Sai Priyanka Mallavolu \and Amara Pavan Kumar}
\date{\today}

\begin{document}
\maketitle
{\let\thefootnote\relax\footnotetext{Preprint submitted to arXiv.}}

\begin{center}
\small
\url{https://dineshresearch.github.io/aerolab/}
\end{center}

\begin{abstract}
\noindent
Generalist language models are increasingly proposed as controllers for embodied agents, yet
whether they can pilot an unmanned aerial vehicle (UAV), closing the navigation and control loop
over long-horizon, partially observed, unfamiliar missions, has not been systematically measured.
Existing drone benchmarks evaluate isolated layers of the control stack: low-level flight control
without language or semantics, or high-level mission planning that abstracts flight control away.
None evaluates a generalist language model as the closed-loop pilot against competent classical and
learned specialists, while also measuring its high-level mission reasoning, across multiple models
on operationally realistic missions under a frozen, latency-aware protocol. We present a benchmark
that fills this gap. Its four real-world-inspired mission worlds (bridge inspection, powerline
inspection, industrial indoor navigation and disaster response) test the perception and navigation
capabilities that challenging scenarios demand: long-horizon detour planning, memory and recovery
from dead ends, active sensing of occluded geometry, and unfamiliar compositions. Every policy,
classical, learned or language-model, acts through an identical shaped-velocity interface above a
conventional flight controller, with disjoint held-out splits and a sensor-out-of-distribution axis.
Under a locked 130-run protocol, no language model completes any mission: a persistent-map planner
reaches $70.6\%$ weighted progress and completes half the held-out missions, while language-model
pilots remain below $10\%$ and fail at the first clearance-critical detour ($0/17$ strict
completions). The same models decompose multi-stage missions reliably (structural score $0.919$)
and ground scenes and intents correctly before failing on metric clearance, a double dissociation
between high-level mission reasoning and low-level closed-loop piloting. An 18-episode frontier
extension reveals a second, distinct barrier: frontier-scale models score $0\%$ throughout, yet
trace-level turn accounting shows they are throughput-bound ($5$--$13$\,s per generation purchases
only $2$--$3$\,s of simulated flight per mission budget) and never reach the detour, an interface
limitation rather than a navigation-capability failure. Model scale moves neither barrier. The
results locate the capability boundary at clearance-critical adaptive navigation rather than
low-level stabilization, prescribe language models at the slow semantic layers above a fast
controller-owned inner loop, and identify spatially grounded representations, controller-side
clearance verification and external persistent memory as the interventions most likely to move the
boundary. The benchmark, frozen protocol manifests, harness adapters and raw run traces are released.
\end{abstract}

\vspace{0.5em}
\noindent\textbf{Keywords:} UAV control, large language models, capability boundary, embodied
agents, latency-aware evaluation, quadrotor control, benchmark reproducibility.

\section{Introduction}
\label{sec:intro}

Whether a generalist language model can \emph{fly} a drone is no longer a speculative question.
Recent demonstrations show a frontier model issuing first-person-view (FPV) velocity and attitude
commands zero-shot, inspecting structures, searching for occluded targets, and coordinating
multiple aircraft~\citep{jirlpilot}; parallel work on manipulation reports generalist agents
outperforming trained vision--language--action (VLA) policies on standardized arm
benchmarks~\citep{astranomy,sensenova,he2026astra,robodojo}. These demonstrations do not yet
establish whether a pretrained model can close the UAV navigation/control loop across
long-horizon, partially observed, unfamiliar missions, which models come closest, where and why
they fail, what they are reliably good at, and which failures can be corrected by instruction
rather than training. Answering these questions requires a reproducible, multi-task,
latency-aware measurement that places a generalist model against competent classical and learned
specialists on the same footing and reports where, why, and at what cost the generalist succeeds
or fails.

This gap is specific and consequential. The UAV literature is densely populated at every layer of
the control stack \emph{except} the one these demonstrations occupy. Physics and reinforcement-learning
(RL) suites evaluate low-level control without semantics or language~\citep{gympybullet,flightmare,
pyflyt,omnidrones,rotorpy}; aerial vision--language navigation (VLN) benchmarks evaluate
language-guided navigation but restrict the task family and usually the action
space~\citep{aerialvln,openuav,citynav,uavon,openfly}; mission-planning platforms explicitly abstract
flight stabilization away~\citep{typefly,uavbench,multiuav}; and the newest aerial-manipulation
suites focus on trained policies~\citep{ambench,airvla,aeromanip}. The ``generalist model as the
low-level pilot'' layer has qualitative demonstrations~\citep{jirlpilot} and arm-domain
results~\citep{astranomy}, but no standardized quantitative drone benchmark. In particular, no
prior study evaluates both the low-level control layer and the high-level mission-reasoning layer
of multiple language models on operationally realistic navigation missions, against competent
classical and learned specialists under a single frozen protocol. \aerolab{} targets exactly this
layer.

\paragraph{Thesis.} A drone pilot is not a single decision at a single rate. It is a hierarchy:
millisecond motor commutation, tens-of-hertz attitude and velocity tracking, and sub-hertz reasoning
about \emph{where to go, what to inspect, and when to abort}. A language model is poorly matched to
the fast layers and well matched to the slow ones. The claim tested here is therefore a
\emph{latency $\times$ architecture $\times$ cost} statement: \emph{which decision layer each model
class can serve, under realistic inference latency and budget, and with what effect on mission
success.} We organize the study around five research questions (\S\ref{sec:questions}): can
generalist models close the loop at all (RQ1); which models can, and which is best (RQ2); what they
are reliably good at (RQ3); which failures the interface contract can correct by instruction and
which resist it (RQ4); and why the resistant failures arise and how research should move to address
them (RQ5). Benchmarks that freeze the simulator during inference, hide the controller, or report
only aggregate success cannot answer these questions. \aerolab{} is the evaluation framework built
to answer them, and to re-answer them for future models under the same protocol.
Figure~\ref{fig:teaser} (\S\ref{subsec:overview}) contrasts the two system designs the framework
separates.

\paragraph{Contributions.}
\begin{enumerate}[label=(\roman*)]
\item \textbf{A frozen capability-boundary measurement, and a two-barrier separation (RQ1--RQ2).}
Under a locked 130-run protocol, no language model completes any mission: a persistent-map planner
completes half the held-out missions ($70.6\%$ weighted progress) while LLM pilots stay below
$10\%$ and fail at the first clearance-critical detour ($0/17$ strict completions); contract
violations and hosted-agent infrastructure failures emerge as failure axes unique to the agentic
setting. An 18-episode frontier extension on the identical layouts scores $0\%$ throughout, but
trace-level turn accounting shows these runs are throughput-bound \emph{before} the first detour
($5$--$13$\,s per generation buys $2$--$3$\,s of simulated flight per budget), not capability-bound
\emph{at} it. The evaluation thus separates two distinct barriers, interface throughput and
navigation capability, and shows that model scale moves neither. All scores are paused-clock
ceilings with explicit denominators (\S\ref{subsec:results}, \S\ref{subsec:extension}).
\item \textbf{A diagnostic capability analysis (RQ3--RQ4).} Mission decomposition, scene grounding
and intent selection are measured strengths; the action contract and mission structure are
teachable by instruction; clearance geometry, latency compensation and persistent metric memory
resist instruction. The analysis locates the boundary in adaptive navigation, not low-level
stabilization (\S\ref{sec:prelim}, \S\ref{sec:discussion}).
\item \textbf{Causes and a research agenda (RQ5).} The resistant failures are traced to substrate
properties (tokenized numeric observations, autoregressive decoding latency, context-bounded
history) and converted into concrete directions: spatially grounded representations,
controller-side clearance verification,
external persistent memory, and the real-time clock sweep (\S\ref{sec:discussion}).
\item \textbf{A reproducible evaluation framework.} An explicit control
decomposition separates model-facing decisions (goals, skills, judgments; $\le 10\hz$) from
controller-facing motor commands ($50$--$1000\hz$); every policy, classical, behavior-cloned,
or language-model, shares the \emph{same} shaped world-frame velocity interface
above a conventional flight controller, and models never emit motor commands
(\S\ref{sec:interfaces}). A latency-aware clock protocol (paused, real-time,
hover-while-thinking) turns inference latency into a measured quantity; the frozen matrix is the
paused-clock condition, and the real-time condition is specified but not evaluated here
(\S\ref{subsec:clock}). Four real-world-inspired mission worlds (bridge inspection, powerline
inspection, industrial indoor navigation and disaster response) exercise the perception and
navigation capabilities that challenging operational scenarios demand: long-horizon detour
planning, memory and recovery from dead ends, active sensing of occluded geometry, and unfamiliar
compositions, with disjoint splits, a sensor-OOD axis, first-contact terminal scoring, and
layout-level bootstrap uncertainty (\S\ref{sec:benchmark}, \S\ref{sec:protocol}).
\item \textbf{A multi-harness evaluation layer.} The simulator and baselines run on commodity
hardware; model inference uses hosted APIs through a restricted, trace-logged harness with a
compact lossless observation encoding, and a harness-agnostic adapter layer (opencode, Codex CLI,
Claude Code, Qoder CLI) lets any agent harness pilot the same frozen worlds
(\S\ref{subsec:harness}, Appendix~\ref{app:reuse}). The framework is released to support re-running
the protocol and evaluating future models.
\end{enumerate}

\paragraph{Scope and limitations.} This work establishes the research questions, the evaluation
framework and a frozen evaluation; its rankings are model-specific measurements under one
protocol, not universal claims about model families. \aerolab{} is a benchmark layer on an
existing simulation substrate (\S\ref{sec:benchmark}, Appendix~\ref{app:reuse}). The research
target is \emph{adaptive navigation and control strategy} (long-horizon route choice, memory and
recovery, active sensing, and unfamiliar combinations without task-specific retraining), not
superior low-level stabilization. Velocity commands sit above a conventional flight controller;
paused simulation is not real-time flight; a memoryless behavior-cloning comparator is not a tuned
RL specialist; and generated-controller code is an agent-plus-harness track, not evidence of
per-tick neural motor control. These boundaries are stated explicitly throughout.
\section{Research Questions and Hypotheses}
\label{sec:questions}
\label{subsec:rq}

This paper is organized around five research questions. The benchmark and evaluation framework
(\S\ref{sec:benchmark}--\S\ref{sec:protocol}) are built to answer them and are released so that
the same questions can be evaluated for future models.

\begin{enumerate}[label=\textbf{RQ\arabic*.},leftmargin=3.2em]
\item \textbf{Can generalist language models pilot UAVs at all?} Can a pretrained model agent
close the navigation/control loop zero-shot (no task-specific weight training, no test-example
demonstrations) across long-horizon, partially observed, unfamiliar missions, and how does it
compare with competent classical and learned specialists under the same interface and protocol?
\item \textbf{Which models can, and which is best?} Among the models evaluated, which close the
loop, where does each fail, and are the differences statistically and practically meaningful?
If no model completes the missions, which comes closest, and what failure axes (capability,
contract compliance, infrastructure reliability) separate them?
\item \textbf{What are language models reliably good at in this setting?} Which competences
survive even when closed-loop piloting fails (mission decomposition, scene grounding, intent
selection, qualitative route reasoning), and at which decision layers can a pilot architecture
exploit them?
\item \textbf{What can be taught, and what resists instruction?} Which failures are corrected by
the interface contract and prompt-level instruction (declaration format, action bounds, mission
structure, observation usage), and which persist despite correct instruction, locating the
boundary between instructable behavior and limitations that require training or architectural
change?
\item \textbf{Why do the resistant failures arise, and how should research move?} What substrate
properties (tokenized numeric observations, autoregressive latency, context-bounded history)
explain the resistant failures, and which concrete research directions (spatially grounded
representations, controller-side verification, external memory, real-time
evaluation) do they motivate?
\end{enumerate}

We pre-register three hypotheses: (H1) a generalist pilot matches or
exceeds reactive control on missions requiring detours, recovery and active sensing; (H2) a
persistent-map planner is a strong comparator that may solve the same challenges, so difficulty is
not an automatic LLM advantage; (H3) gains concentrate on unfamiliar compositions rather
than familiar layouts. All three are tested against the frozen evaluation; negative findings are
reported as valid outcomes.

The questions map onto the paper as follows. RQ1 and RQ2 are answered by the frozen 130-run
evaluation (\S\ref{subsec:results}) and the frontier extension arm
(\S\ref{subsec:extension}), which evaluates three hosted frontier models on the
same frozen layouts. RQ3 and RQ4 are answered by the capability analysis
(\S\ref{sec:prelim}), combining frozen capability events with development-stage commander,
piloting and vision evidence. RQ5 is answered in \S\ref{sec:discussion}, which converts the
measured failure modes into a research agenda and states the limitations that bound every answer.
The evaluation framework itself (control decomposition, shared interface, worlds, clock protocol,
scoring, and the multi-harness evaluation layer) is specified in
\S\ref{sec:benchmark}--\S\ref{sec:protocol} so that each answer is reproducible and each question
can be re-evaluated for future models.
\section{Related Work and Literature Survey}
\label{sec:related}

We organize the field by \emph{which layer of the control stack a work evaluates}
(\S\ref{subsec:layers}), then trace the \emph{chronology of control policies}
(\S\ref{subsec:chronology}), and finally examine the two threads \aerolab{} draws together:
generalist models as policies (\S\ref{subsec:generalist}) and real-time execution and latency
(\S\ref{subsec:latency}). We close with the
simulation substrates (\S\ref{subsec:sims}) and evaluation methodology (\S\ref{subsec:eval}) that
inform our design. Recent surveys provide complementary breadth~\citep{vlnsurvey,uavembodied}.

\subsection{The four-layer evaluation landscape}
\label{subsec:layers}

Drone simulators and benchmarks are abundant but partitioned by layer. Table~\ref{tab:layers}
summarizes what each layer evaluates and what it leaves open for our goal.

\begin{table}[t]
\centering\small
\caption{The UAV evaluation landscape by control-stack layer. Layer~5 is the gap \aerolab{} targets.}
\label{tab:layers}
\begin{tabular}{@{}p{0.30\linewidth}p{0.34\linewidth}p{0.30\linewidth}@{}}
\toprule
\textbf{Layer} & \textbf{Representative work} & \textbf{Missing for our goal} \\
\midrule
1. Physics / control sims \& RL suites &
gym-pybullet-drones~\citep{gympybullet,gympybullet2}, Flightmare~\citep{flightmare}, PyFlyt~\citep{pyflyt}, OmniDrones~\citep{omnidrones}, RotorPy~\citep{rotorpy} &
No semantic tasks, no language, no model-as-policy protocol \\
\addlinespace
2. Aerial VLN / embodied cognition &
AerialVLN~\citep{aerialvln}, AVDN~\citep{avdn}, OpenUAV~\citep{openuav}, CityNav~\citep{citynav}, OpenFly~\citep{openfly}, UAV-ON~\citep{uavon}, BEDI~\citep{bedi} &
Navigation-only family; no specialist-vs-generalist comparison \\
\addlinespace
3. LLM mission planning &
TypeFly~\citep{typefly}, SwarmGPT~\citep{swarmgpt,swarmgpt2}, UAVBench~\citep{uavbench}, MultiUAV-Plat~\citep{multiuav} &
Abstracts flight control away; UAVBench is offline QA \\
\addlinespace
4. Aerial manipulation / VLA &
AM-Bench~\citep{ambench}, AIR-VLA~\citep{airvla}, AeroManip-VLA~\citep{aeromanip} &
Manipulation-only; trained-policy focus \\
\addlinespace
\textbf{5. Generalist model as low-level pilot (open)} &
Astranomy (arms)~\citep{astranomy}, JIRL drone demonstration~\citep{jirlpilot} &
\textbf{No standardized quantitative drone benchmark} \\
\bottomrule
\end{tabular}
\end{table}

\paragraph{Layer 1: control simulators and RL suites.}
gym-pybullet-drones~\citep{gympybullet,gympybullet2} provides a Crazyflie-class quadrotor with a
Gymnasium API and pretrained PPO baselines for hover, trajectory tracking, formation and landing;
Flightmare~\citep{flightmare} decouples a Unity renderer from flexible dynamics, an architectural
precedent we adopt; PyFlyt~\citep{pyflyt} and OmniDrones~\citep{omnidrones} add GPU-parallel
multi-drone RL; RotorPy~\citep{rotorpy} supplies Python multirotor dynamics with aerodynamics and an
SE(3) cascade. These are the ``trained specialists'' a generalist must be compared against, but they
offer no semantic task suite and no language interface.

\paragraph{Layer 2: aerial vision--language navigation.}
AerialVLN~\citep{aerialvln} introduced UAV-VLN over AirSim city scenes with discrete actions;
AVDN~\citep{avdn} added dialog; OpenUAV/TravelUAV~\citep{openuav} moved to continuous 6-DoF flight
with a need-help assistant; CityNav~\citep{citynav} contributed the first large-scale real-world
aerial VLN dataset; OpenFly~\citep{openfly} unified multiple engines; UAV-ON~\citep{uavon} targets
open-world object-goal navigation with a zero-shot multimodal baseline (and high collision rates);
BEDI~\citep{bedi} evaluates embodied skills via a dynamic chain-of-task. Further platforms extend
coverage to cities~\citep{embodiedcity}, offline video QA~\citep{urbanvideo}, indoor
flight~\citep{indooruav}, satellite imagery~\citep{satnav}, and persona-diverse
instructions~\citep{airnav}. AeroVerse~\citep{aeroverse} provides pretraining/finetuning suites.
The common limitation is scope: navigation (or perception) only, and rarely a closed-loop
generalist-vs-specialist comparison at the control layer.

\paragraph{Layer 3: LLM mission planning.}
TypeFly~\citep{typefly} compiles language into mini-language programs; SwarmGPT~\citep{swarmgpt,
swarmgpt2} pairs LLM choreography with a safety filter that does the actual flying;
UAVBench~\citep{uavbench} evaluates 32 LLMs on validated flight scenarios but as \emph{offline
reasoning QA}, not closed-loop flight; MultiUAV-Plat~\citep{multiuav} offers REST APIs, partial
observability and thousands of hidden checks, yet explicitly ``does not address flight
stabilization, continuous trajectory optimization.'' These works establish the mission layer we
build \emph{above}, not the pilot layer we evaluate.

\paragraph{Layer 4: aerial manipulation and VLA data.}
AM-Bench~\citep{ambench} is a modular suite where success depends jointly on learned actions,
low-level control and robot design; AIR-VLA~\citep{airvla} contributes physics simulation plus
thousands of teleoperated demonstrations transferring fixed-base VLA skills to aerial manipulation;
AeroManip-VLA~\citep{aeromanip} scales VLA learning with RL-generated demonstrations. These supply
both the manipulation chronology and reusable demonstration data, but are manipulation-only and
trained-policy-centric.

\paragraph{Layer 5: the generalist-pilot gap.}
Astranomy~\citep{astranomy} reports a generalist agent beating trained VLA/world-model baselines on
arm benchmarks across Direct/Agentic/Orchestrated forms with latency and cost ablations; the JIRL
``Astra as a Drone Pilot'' demonstration~\citep{jirlpilot} shows FPV velocity/attitude control,
inspection, search, racing and multi-agent scratchpads, but as qualitative single runs without
scores, baselines, code or a benchmark. \aerolab{} supplies the missing quantitative evaluation for
drones.

\subsection{A chronology of control policies}
\label{subsec:chronology}

The UAV arc mirrors the manipulation arc with a characteristic lag (Table~\ref{tab:chronology}).
Classical model-based control (cascaded PID, LQR/MPC, geometric SE(3)
tracking~\citep{lee2010}, and minimum-snap trajectories~\citep{mellinger2011}) remains the inner
loop of every modern stack, as codified in PX4~\citep{px4}. Learning-augmented dynamics and early
pixel-to-control gave way to vision-based RL specialists that match or beat optimal control at the
limit, exemplified by champion-level drone racing~\citep{swift2023} and GPU-scale
suites~\citep{gympybullet,pyflyt,omnidrones}. Language then entered as a \emph{high-level}
interface, with planners and navigators emitting waypoints or programs while the classical/RL inner loop
kept flying~\citep{typefly,aerialvln,swarmgpt2,openuav,uavon,seepointfly}. Aerial VLA and world
models arrived next~\citep{airvla,autofly,aerialvla,aeromanip,dreamtofly,skytopia,navdreamer},
roughly two years after their manipulation counterparts~\citep{rt1,rt2,openvla,pi0,pi05,unisim,
genie,cosmos}. Finally, in 2026, the generalist-as-policy moment arrived \emph{simultaneously} for
arms and drones~\citep{astranomy,jirlpilot,sensenova,he2026astra,flybycode}. The implication is
direct: every prior stage has a suite; the generalist-pilot stage does not. That is the artifact
\aerolab{} provides, analogous to how LIBERO~\citep{libero} and RoboDojo~\citep{robodojo} served
manipulation.

\begin{table}[t]
\centering\small
\caption{Control-policy chronology: manipulation (M) and UAV (U) stages side by side.}
\label{tab:chronology}
\begin{tabular}{@{}p{0.16\linewidth}p{0.30\linewidth}p{0.18\linewidth}p{0.26\linewidth}@{}}
\toprule
\textbf{Stage} & \textbf{Idea} & \textbf{Interface} & \textbf{Who is trained} \\
\midrule
M1 / U1 ($-$2015) & Classical PID/SE(3)/min-snap~\citep{lee2010,mellinger2011} & thrusts, rates & nobody (hand-tuned) \\
M2 / U2 (2017--20) & Learned dynamics, pixel-to-control~\citep{qtopt} & rates/thrusts & small nets \\
U3 (2021--24) & Vision RL specialists~\citep{swift2023,gympybullet} & velocities/rates & RL per task \\
M3 / U4 (2023--25) & Language enters; VLN/LLM planners~\citep{typefly,openuav} & waypoints/\allowbreak programs & nav models or nobody \\
M3+M4 / U5 (2025--26) & VLA + world models~\citep{pi0,airvla,skytopia} & continuous control & VLA/world-model per domain \\
M5 / U6 (2026--) & Generalist zero-shot policy~\citep{astranomy,jirlpilot} & raw control in JSON & \textbf{nobody} \\
\bottomrule
\end{tabular}
\end{table}

\subsection{Generalist models as robot policies}
\label{subsec:generalist}

The closest evidence comes from manipulation. Astranomy~\citep{astranomy} frames three policy
forms: \emph{Direct} (the model emits actions), \emph{Agentic} (a persistent session with tools and
a scratchpad), and \emph{Orchestrated} (the model supervises a learned policy), and reports that an
agentic generalist can surpass trained specialists. The SenseNova report~\citep{sensenova}
systematizes an in-context ``knowledge package'' protocol over a dozen manipulation benchmarks with
a System-2/System-1 loop; He et al.~\citep{he2026astra} show body knowledge and experience reuse make
generalists competitive; and early RoboDojo evaluations~\citep{robodojo} probe the same boundary.
For drones specifically, DroneCATS~\citep{dronecats} evaluates multimodal LLMs as generalist VLA
agents across commanding, approaching, tracking and searching (the most directly relevant prior
evaluation), while a minimal-interface study~\citep{minimalinterface} shows zero-shot agents with
small action interfaces rivaling industrial-scale policies in VLN. Fly-by-Code~\citep{flybycode}
couples an embodied coding agent to active visual and physical feedback for aerial manipulation.
Together these establish that the generalist-pilot question is live and measurable, but none
provides a frozen, multi-capability, latency-aware \emph{navigation/control} drone benchmark with
classical and learned comparators, the niche \aerolab{} fills. The agentic harness we use follows
the reasoning-plus-acting paradigm~\citep{react} and code-as-action
lineage~\citep{codeaspolicies,saycan}, with tools exposed over the Model Context
Protocol~\citep{mcp}.

\subsection{Real-time execution, latency, and the paused-simulator confound}
\label{subsec:latency}

A pilot that thinks for seconds cannot naively close a millisecond loop. Two responses dominate.
The first is \emph{architectural}: keep a fast conventional inner loop and let the model emit slow
setpoints: the JIRL demonstration runs Astra at $2\hz$ (velocity) / $10\hz$ (attitude) above
$20$--$250\hz$ inner loops~\citep{jirlpilot}, mirroring PX4 offboard control~\citep{px4}. The second
is \emph{algorithmic}: action chunking with real-time execution (RTC)~\citep{rtc} and streaming
inference (Reflex)~\citep{reflex} overlap inference with execution to hide latency; AERIAL~\citep{aerial}
selects among models by mission and latency budget. A third, common in demonstration systems, is to \emph{pause the
simulator during inference}~\citep{jirlpilot,astranomy}, which yields a zero-latency ceiling that
does not transfer to hardware where the world keeps moving. \aerolab{} treats this explicitly:
real-time is the primary condition, paused is an ablation, and a hover-while-thinking mode
interpolates between them, with staleness and a safety fallback to classical control. To our
knowledge no drone benchmark yet reports latency-aware scores; making inference cost a measured
axis is a protocol contribution.

\subsection{Simulation substrates}
\label{subsec:sims}

\aerolab{} is built on \crazyflow{}~\citep{crazyflow}, a JAX-native, differentiable drone simulator
over MuJoCo~MJX~\citep{mujoco2012,mjx,jax} with real-identified Crazyflie dynamics, batched
$\texttt{n\_worlds}\times\texttt{n\_drones}$ scaling, built-in Mellinger SE(3) control, and MuJoCo
raycast/rendering. We chose it over alternatives for specific reasons. Heavy game-engine stacks
(AirSim~\citep{airsim}, now archived, and Isaac Sim/Orbit~\citep{orbit}) offer photorealism but add
a renderer bridge, double-dynamics risk, and (for Isaac) a Linux/GPU requirement; AirSim in
particular underpins many Layer-2 benchmarks~\citep{aerialvln,embodiedcity,uavon} and is cited here
as \emph{prior-work context}, not as our platform. PyBullet-based gym-pybullet-drones~\citep{gympybullet}
provides conventional controllers but lacks prebuilt wheels past Python~3.10 and scales less
favorably. \crazyflow{} offers a lightweight CPU installation, GPU scaling lineage (the same MuJoCo engine
behind LIBERO~\citep{libero}/robosuite), real-identified sim-to-real dynamics, and active
maintenance. The trade-off is that MuJoCo is \emph{not} photoreal; we mitigate with textured
scenes and visual domain randomization and report a transfer gap rather than claiming photographic
fidelity. The TUM \code{lsy\_drone\_racing} benchmark~\citep{lsyracing}, also \crazyflow{}-based and
MIT-licensed, provides a working sim-to-real ROS bridge and gate assets whose MuJoCo geometry
transfers visually to hardware (Fig.~\ref{fig:sim2real}); we adopt its task/config/scoring patterns.

\subsection{Evaluation methodology}
\label{subsec:eval}

Four methodological lessons shape \aerolab{}. First, \emph{observation tiers must be explicit}: a
``vision-only'' claim is invalidated if the observation also returns privileged pose and goal; we
report oracle-state, pixels$+$proprioception, and pixels-only tiers separately. Second,
\emph{fairness confounds must be controlled}: a model at $2$--$10\hz$ versus a specialist at
$50$--$250\hz$ is not an equal-rate comparison, and a paused inner loop is a fantasy ceiling; we
provide an equal-rate specialist condition and define exactly what freezes. Third, \emph{semantic
scoring must be perception-grounded and leakage-free}: frustum-only scoring bypasses perception and
report-based scoring rewards hallucination, so success requires the target in view, in range, and a
correct grounded action, with evaluator-only geometry never fed to any policy. These mirror the
hidden-predicate task structure of manipulation benchmarks~\citep{libero,robodojo,ambench} and the
hidden-check design of MultiUAV-Plat~\citep{multiuav}, adapted to closed-loop flight. Fourth,
\emph{agentic scores must be turn-accounted}: a harness that spends one model generation per
environment step can exhaust a mission budget before the task's first challenge, so a zero score
may measure interface throughput rather than task capability; we decompose counted turns into
thinking, text and tool-use events and keep the two regimes distinct (\S\ref{subsec:extension}).
Finally, sim-to-real claims are bounded: a sim-to-real-ready interface and a measured transfer gap, not a
claim that every task transfers.

\subsection{Positioning}
\label{subsec:positioning}

Table~\ref{tab:positioning} contrasts \aerolab{} with the layers above. No prior drone artifact
simultaneously targets diverse semantic tasks, closed-loop low-level control, FPV observation,
trained specialist baselines, a zero-shot generalist policy, a latency/cost-aware protocol, and
reproducible code. \aerolab{} targets this conjunction. The contribution is the empirical
characterization of the capability boundary, the evaluation protocol, and a multi-harness
framework for evaluating future models under the same conditions. Several axes remain partial:
the frozen runs use the paused clock (the latency sweep is specified but not evaluated), the
learned comparator is behavior-cloning imitation rather than a tuned RL specialist, and vision is
a single development pilot rather than a frozen track. These limitations are stated explicitly
throughout. Table~\ref{tab:benchmarks} makes the comparison with the closest named
evaluations explicit.

\begin{table}[t]
\centering\scriptsize
\caption{Closest named evaluations, by protocol axis. \ding{51} = reported/covered; $\sim$ =
partial; -- = not reported.
Loop = closed-loop low-level control through a shared interface; Latency = inference latency as a
measured protocol axis (not merely wall-time reporting); Baselines = classical/learned specialists
(LLM-only = language models compared against each other); Splits/OOD = disjoint held-out splits
plus a sensor-OOD axis; Freeze = hash-locked protocol with public manifests and traces. Entries
follow the cited publications. AeroLab's Latency entry is partial: the frozen runs use the
paused clock; the real-time/hover latency sweep is specified but not evaluated. Manifests and
traces are archived and released.}
\label{tab:benchmarks}
\begin{tabular}{@{}lcccccc@{}}
\toprule
\textbf{Evaluation} & \textbf{Domain} & \textbf{Loop} & \textbf{Latency} & \textbf{Baselines} & \textbf{Splits/OOD} & \textbf{Freeze} \\
\midrule
DroneCATS~\citep{dronecats} & UAV & \ding{51} & -- & LLM-only & -- & -- \\
RoboDojo--Astra~\citep{robodojo} & arms & \ding{51} & $\sim$ & \ding{51} & $\sim$ & $\sim$ \\
Astranomy~\citep{astranomy} & arms & \ding{51} & \ding{51} & \ding{51} & -- & -- \\
UAVBench~\citep{uavbench} & UAV & -- & -- & LLM-only & -- & -- \\
\aerolab{} (this work) & UAV & \ding{51} & $\sim$ & \ding{51} & \ding{51} & $\sim$ \\
\bottomrule
\end{tabular}
\end{table}

\begin{table}[t]
\centering\small
\caption{Capability coverage across layers (\ding{51} = covered, $\sim$ = partial). \aerolab{} targets the conjunction. AeroLab partials: trained specialists = a BC imitation comparator is evaluated, a tuned RL specialist is deferred to future work; vision-only FPV = one RGB+depth pilot, the frozen matrix is depth-track; latency/cost and reproducible code are partial for the reasons in Table~\ref{tab:benchmarks}.}
\label{tab:positioning}
\begin{tabular}{@{}lcccccc@{}}
\toprule
\textbf{Capability} & \textbf{L1} & \textbf{L2} & \textbf{L3} & \textbf{L4} & \textbf{L5} & \textbf{AeroLab} \\
\midrule
Diverse semantic tasks            & -- & $\sim$ & \ding{51} & $\sim$ & \ding{51} & \ding{51} \\
Closed-loop low-level control     & \ding{51} & $\sim$ & -- & \ding{51} & \ding{51} & \ding{51} \\
Vision-only FPV observation       & -- & \ding{51} & -- & \ding{51} & \ding{51} & $\sim$ \\
Trained specialist baselines      & \ding{51} & $\sim$ & -- & \ding{51} & -- & $\sim$ \\
Generalist zero-shot policy       & -- & $\sim$ & \ding{51} & -- & \ding{51} & \ding{51} \\
Latency/cost-aware protocol       & -- & -- & -- & -- & $\sim$ & $\sim$ \\
Reproducible code + leaderboard   & \ding{51} & \ding{51} & \ding{51} & \ding{51} & -- & $\sim$ \\
\bottomrule
\end{tabular}
\end{table}
\section{The AeroLab Benchmark}
\label{sec:benchmark}

\begin{figure}[t]
\centering
\begin{tikzpicture}[
  font=\small\sffamily,
  block/.style={draw,rounded corners=2pt,align=center,minimum height=8mm,inner sep=4pt,fill=blue!4,text width=4.6cm},
  slow/.style={block,fill=orange!12},
  fast/.style={block,fill=green!8},
  io/.style={draw,rounded corners=2pt,align=center,inner sep=4pt,fill=gray!10,text width=3.0cm,font=\scriptsize\sffamily},
  arr/.style={-{Stealth[length=2.2mm]},thick},
  lab/.style={font=\scriptsize\sffamily,align=center}
]
\node[slow] (cmd) {Commander (LLM)\\goals, skills, judgments};
\node[slow,below=5mm of cmd] (policy) {Policy\\classical / BC / LLM};
\node[fast,below=5mm of policy] (vel) {Shaped \vel{} front end\\accel/jerk/tilt limits};
\node[fast,below=5mm of vel] (ctrl) {Conventional controller\\Mellinger SE(3) cascade};
\node[fast,below=5mm of ctrl] (dyn) {\crazyflow{} dynamics\\MuJoCo~MJX, $500\hz$};
\node[io,below=5mm of dyn] (scene) {World scene (MJCF)};
\node[io,right=7mm of policy] (enc) {Compact lossless\\observation encoder};
\node[io,right=7mm of dyn] (sens) {Sensors\\proprio + depth $10\hz$ + RGB};
\node[io,left=7mm of cmd] (clock) {Clock manager\\paused / real-time / hover};
\node[io,left=7mm of scene] (eval) {Evaluator / scorer\\(geometry hidden)};

\draw[arr] (cmd) -- (policy);
\draw[arr] (policy) -- (vel);
\draw[arr] (vel) -- (ctrl);
\draw[arr] (ctrl) -- (dyn);
\draw[arr] (dyn) -- (scene);
\draw[arr] (dyn) -- (sens);
\draw[arr] (sens) -- (enc);
\draw[arr] (enc) -- (policy);
\draw[arr] (eval) -- (scene);
\draw[arr,dashed] (clock) -- (cmd);
\draw[arr,dashed] (clock.south) |- ([yshift=3mm]ctrl.west) -- (ctrl.west);

\begin{scope}[on background layer]
\node[draw,dashed,rounded corners,fit=(cmd)(policy),inner sep=4pt] {};
\node[draw,dashed,rounded corners,fit=(vel)(ctrl)(dyn),inner sep=4pt] {};
\end{scope}
\end{tikzpicture}
\caption{\aerolab{} system pipeline. Models (orange) emit slow goals/skills/judgments; a shared
shaped velocity front end and conventional controller (green) emit fast motor commands. The
evaluator holds world geometry hidden from every policy; the clock manager makes inference latency
a measured quantity.}
\label{fig:arch}
\end{figure}
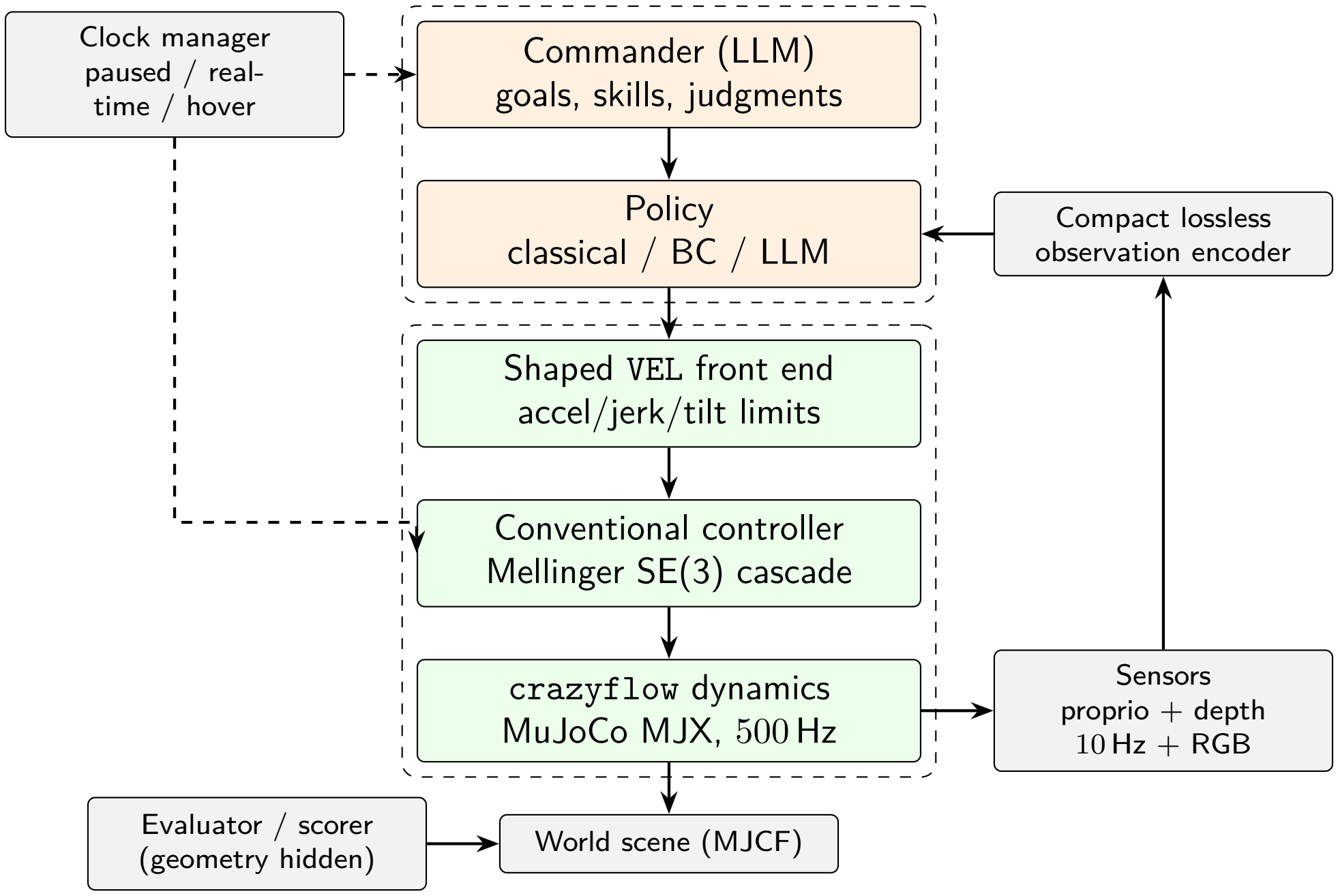

To answer RQ1--RQ5 (\S\ref{sec:questions}) we built \aerolab{}, a benchmark \emph{layer} on an
existing simulation substrate. The framework is designed for reuse: the
worlds, sensors, scoring, clock protocol and multi-harness evaluation layer are released so that
other researchers can re-run the frozen protocol and evaluate future models on identical layouts
(Appendix~\ref{app:reuse}).
This section motivates and overviews the framework (\S\ref{subsec:overview}), then describes the
substrate (\S\ref{subsec:platform}), the shared control interface
(\S\ref{subsec:vel}), the observation/action contract (\S\ref{subsec:obs}), the worlds and
capabilities (\S\ref{subsec:worlds}), sensing (\S\ref{subsec:sensing}), scoring
(\S\ref{subsec:scoring}), the clock protocol (\S\ref{subsec:clock}), and the harness
(\S\ref{subsec:harness}). Figure~\ref{fig:arch} shows the system pipeline.

\subsection{AeroLab: motivation, scope and features}
\label{subsec:overview}

\paragraph{Motivation.} Qualitative demonstrations show that a generalist language model can issue
flight commands zero-shot~\citep{jirlpilot}, and arm-domain benchmarks show generalist agents
beating trained specialists~\citep{astranomy,robodojo}; but no drone artifact measures, under one
frozen protocol, whether such a model can \emph{close the navigation/control loop} on operationally
realistic missions against competent classical and learned specialists. Existing suites are
partitioned by control layer (\S\ref{sec:related}): physics/RL suites have no semantics, aerial VLN
benchmarks restrict the task family and action space, and mission-planning platforms abstract flight
control away. Answering RQ1--RQ5 therefore requires an artifact that simultaneously provides
(i)~missions whose difficulty comes from adaptive navigation (detours, dead ends, occlusions,
unfamiliar compositions) rather than from tuning gaps narrower; (ii)~one shared interface and inner
loop so that score differences attribute to the decision layer, not the flight stack;
(iii)~inference latency as a measured protocol axis rather than a hidden confound;
(iv)~leakage-free scoring with per-capability events and explicit denominators; (v)~hash-locked
reproducibility with disjoint held-out splits; and (vi)~harness independence, so the community can
re-run the protocol with its own coding agent and evaluate future models as they appear.
\aerolab{} is that artifact: a benchmark and evaluation framework, not a new simulator and not a new
controller. It contributes the worlds and their generators, the observation/action and clock
contracts, the hidden-check scorer, the freeze machinery, and the multi-harness evaluation layer,
all above the \crazyflow{} substrate.

\paragraph{What it does.} One episode runs as a closed loop: a policy (classical navigator,
behavior-cloned MLP, or a language model acting through an agentic harness) receives mission text
plus compact sensor observations and emits shaped world-frame velocity commands; the shared front
end and conventional SE(3) controller turn them into motor commands at $50$--$1000\hz$; the
simulator advances; calibrated sensors return the next observation; and an evaluator that holds all
world geometry hidden scores checkpoints, clearance, collisions and capability events. A clock
manager decides whether simulation pauses, runs in real time, or holds a leashed hover while the
model thinks, and every harness attempt archives its raw trace, configuration, budgets and score
snapshot.

\begin{figure}[t]
\centering
\resizebox{\linewidth}{!}{%
\begin{tikzpicture}[
  font=\scriptsize\sffamily,
  b/.style={draw,rounded corners=2pt,align=center,minimum height=8mm,inner sep=5pt,fill=blue!4},
  m/.style={b,fill=orange!14},
  c/.style={b,fill=green!10},
  arr/.style={-{Stealth[length=2mm]},thick},
  lbl/.style={font=\scriptsize\sffamily\bfseries,anchor=west}
]
\node[lbl] at (0,3.0) {CONTROL DECOMPOSITION (DESIGN; COMMANDER PROBE MEASURED)};
\node[b] (o1) at (0,0.7) {Observation};
\node[m,right=6mm of o1,text width=2.5cm] (cmd) {LLM commander\\goals, subgoals\\$0.1$--$1\hz$};
\node[m,right=6mm of cmd,text width=2.2cm] (pil) {model pilot\\skills, setpoints\\$2$--$10\hz$ (LLM)};
\node[c,right=6mm of pil,text width=2.2cm] (vel1) {shaped \vel{} +\\Mellinger SE(3)\\$50$--$100\hz$};
\node[c,right=6mm of vel1,text width=1.9cm] (in1) {inner loop\\$500\hz$--$1\text{kHz}$};
\node[b,right=6mm of in1] (a1) {Action};
\draw[arr] (o1) -- (cmd);
\draw[arr] (cmd) -- (pil);
\draw[arr] (pil) -- (vel1);
\draw[arr] (vel1) -- (in1);
\draw[arr] (in1) -- (a1);
\node[c,above=7mm of vel1] (rea) {reactive depth avoidance, $20$--$50\hz$};
\draw[arr] (rea) -- (vel1);
\node[lbl] at (0,-1.2) {LLM AS PILOT (FROZEN EVALUATED ARM)};
\node[b] (o2) at (0,-2.4) {Observation};
\node[m,right=6mm of o2,text width=6.4cm] (llm) {LLM agent: one model in both slow roles;\\writes per-episode pilot code over the same\\discrete menu; no pretrained motor policy};
\node[c,right=6mm of llm,text width=3.0cm] (vel2) {identical shaped \vel{}\\envelope + inner loop};
\node[b,right=6mm of vel2] (a2) {Action};
\draw[arr] (o2) -- (llm);
\draw[arr] (llm) -- (vel2);
\draw[arr] (vel2) -- (a2);
\end{tikzpicture}%
}
\caption{Two ways to turn an observation into flight. Top: \aerolab{}'s control decomposition
separates slow model-facing decisions from fast controller-facing commands; every policy shares the
same shaped velocity envelope and inner loop. Bottom: the evaluated LLM-as-pilot arm, where one
language model owns both slow roles through a restricted, trace-logged agentic harness. The frozen
evaluation measures the bottom design against classical and learned specialists that occupy the top
design's planner role: $70.6\%$ weighted progress for the persistent-map planner versus $<10\%$ for
both LLM pilots (\S\ref{subsec:results}).}
\label{fig:teaser}
\end{figure}
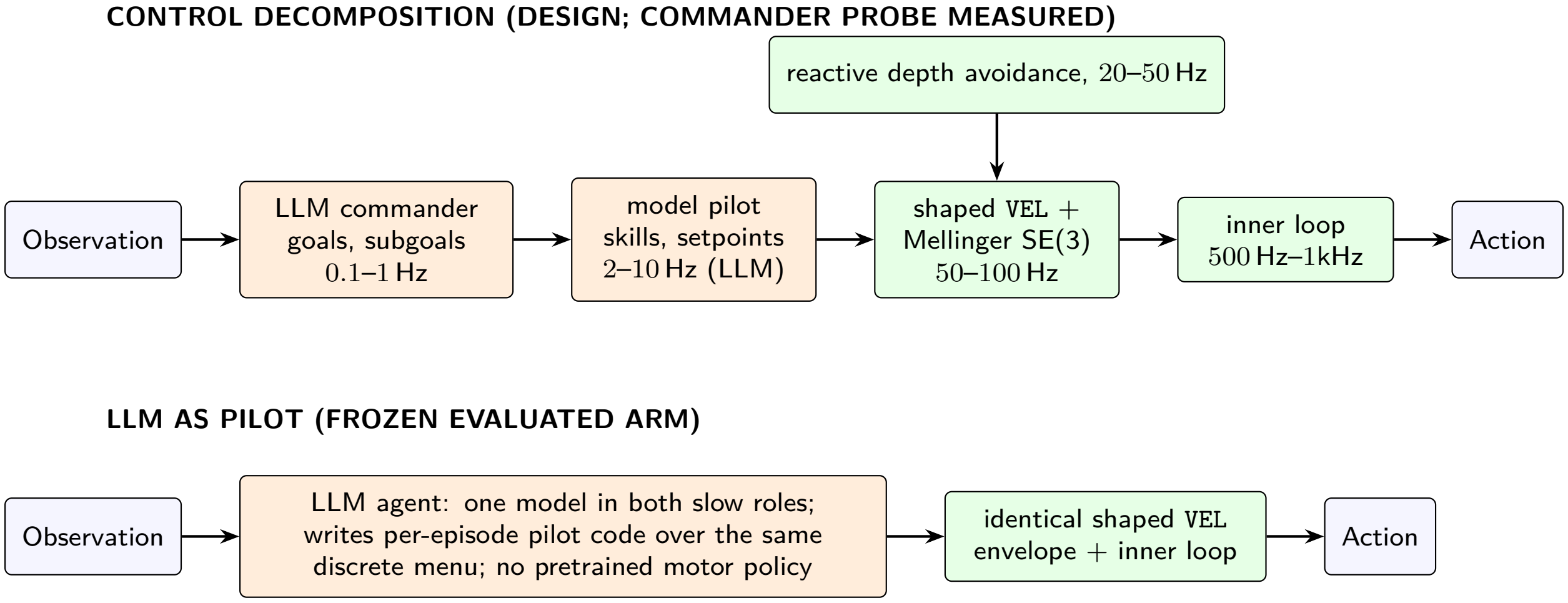

\paragraph{Control decomposition.} Figure~\ref{fig:teaser} contrasts the two system designs the
framework separates: the decomposition as design (top), with distinct commander and pilot slow
roles, and the frozen evaluated LLM-as-pilot arm (bottom), where one language model owns both slow
roles through the restricted, trace-logged harness; every arm acts above the identical shaped
velocity envelope and inner loop, so score differences attribute to the decision layer rather than
the flight stack (\S\ref{sec:interfaces}).

\paragraph{Features.}
\begin{itemize}
\item \textbf{Mission worlds with versioned generators.} Four real-world-inspired mission worlds
(bridge inspection, powerline inspection, industrial indoor navigation, disaster response) plus an
auxiliary racing course; seeded layout generators in two generations (scenario geometry and
adaptive capability compositions), each layout identified by a hash (\S\ref{subsec:worlds}).
\item \textbf{One shared control contract.} Every policy acts through the same shaped velocity
envelope above the same conventional controller; models never emit motor commands; the contract is
versioned by a protocol hash (\S\ref{subsec:vel}, \S\ref{sec:interfaces}).
\item \textbf{Calibrated, degradable sensing.} Raycast depth validated against analytic geometry,
RGB and proprioception; position-dependent noise/latency, configurable rates and dropout, and a
frozen sensor-OOD condition; missing depth is unknown, never free space
(\S\ref{subsec:obs}, \S\ref{subsec:sensing}).
\item \textbf{Latency-aware clock protocol.} Paused, real-time and hover-while-thinking modes with
real-time-factor and staleness diagnostics, making inference cost a measured quantity
(\S\ref{subsec:clock}).
\item \textbf{Leakage-free hidden-check scoring.} First-contact terminal semantics, weighted
pre-contact progress, margin compliance, and capability events (detour, recovery, active sensing,
reserved compositions) with explicit denominators (\S\ref{subsec:scoring}).
\item \textbf{Freeze machinery.} Protocol, source, prompt, checkpoint and layout hashes locked in a
manifest before test evaluation; the test split refuses to run without a matching manifest;
infrastructure-only retries, no best-of-N (\S\ref{sec:protocol}, Appendix~\ref{app:freeze}).
\item \textbf{Harness-agnostic evaluation layer.} One MCP world-tool contract piloted by any
MCP-capable coding agent, with first-class adapters for opencode, Codex CLI, Claude Code and Qoder
CLI, per-run tool isolation, budget gates and full trace archives (\S\ref{subsec:harness}).
\item \textbf{CPU-first reproducibility.} Simulator, baselines and verification run on a commodity
CPU-only machine; model inference uses hosted APIs; code, frozen manifests, prompts and raw run
traces are released (Appendix~\ref{app:reuse}).
\end{itemize}

\subsection{Simulation platform}
\label{subsec:platform}

The core is \crazyflow{}~\citep{crazyflow}, a JAX-native~\citep{jax}, differentiable simulator over
MuJoCo~MJX~\citep{mujoco2012,mjx}. It provides four selectable dynamics models: \code{first\_principles}
(full analytical, real-identified parameters, most accurate for transfer), \code{so\_rpy},
\code{so\_rpy\_rotor} (first-order motor lag), and \code{so\_rpy\_rotor\_drag} (translational and
rotational drag, recommended fitted model), all sharing one state representation and control
interface. Airframes include Crazyflie~2.x (\code{cf2x\_L250/P250/T350}), the brushless
\code{cf21B\_500}, and the PX4-class Holybro~X500~V2 (\code{hb\_x500}). Five control modes
(\code{state}, \code{attitude}, \code{body\_rate}, \code{force\_torque}, \code{rotor\_vel}) are
available, with a built-in Mellinger SE(3) geometric controller~\citep{mellinger2011,lee2010} that
serves as the classical inner loop. Dynamics run at $500\hz$ with a $100\hz$ state/control rate;
batched $\texttt{n\_worlds}\times\texttt{n\_drones}$ execution reaches ${\sim}15.6$M steps/s on a
desktop CPU and ${\sim}914$M steps/s on a high-end GPU~\citep{crazyflow}. \aerolab{}'s local runs
use a commodity CPU development machine: the first step JIT-compiles (${\sim}20$\,s), then steps cost ${\sim}0.1\ms$. GPU
and photoreal-splat paths are implemented but lazy-gated and deferred to future work.

\subsection{The shared shaped velocity interface}
\label{subsec:vel}

Every policy acts through the \emph{same} world-frame velocity interface, never through motor
commands. A command is $[v_x, v_y, v_z, \psi]$ with componentwise bounds $\pm 1.2$\,m/s and yaw
$\psi\in[-\pi,\pi]$, held for $1$--$10$ ticks at $100\hz$. The shaped \vel{} front end smooths
references with horizontal acceleration $\le 3.0$\,m/s$^2$, vertical acceleration $\le 2.0$\,m/s$^2$,
per-axis jerk $\le 20.0$\,m/s$^3$, and a $0.15$\,s approach time constant; the desired thrust-vector
tilt is capped at $30^\circ$. A zero command holds a leashed position reference, and airborne spawn
begins in calibrated hover. Because motor/attitude dynamics can still overshoot, the contract is
explicitly \emph{not} obstacle avoidance or a safety guarantee: policies must ramp commands, monitor
measured velocity/tilt, and brake early. This interface is identical for classical, behavior-cloned
and language-model pilots, which is what makes the comparison fair and the
sim-to-real interface meaningful (it mirrors PX4 offboard / Crazyflie commander
setpoints~\citep{px4}). The controller contract is versioned by a protocol hash
(\code{3a10ac5b\ldots}; full digest in Appendix~\ref{app:freeze});
results obtained under an earlier, incompatible contract are not poolable with current ones.

\subsection{Observation and action contract}
\label{subsec:obs}

Proprioception comprises position, world velocity, quaternion (xyzw), and angular velocity.
Depth is a calibrated $24\times 32$ (H$\times$W) forward ray-distance image at $10\hz$, row-major,
with a range limit, capture time, and captured camera position/rotation. The wire encoding is
compact and \emph{lossless}: a null pixel is invalid/dropout (unknown, not free space); a pixel equal
to \code{max\_range} means no hit within range; validity and hit masks follow from these rules and
are not transmitted separately, and the static ray calibration is recomputable from intrinsics.
This reduces a full observation from ${\sim}74{,}857$ to ${\sim}6{,}382$ characters
($0.085\times$, ${\sim}21$k$\to{\sim}1.8$k tokens), the dominant factor in token usage and cost for the LLM track.
Local camera rays are rotated by the \emph{captured} camera rotation (not the current pose) and
translated by the captured camera position to back-project depth into world points. Oracle
localization is shared by all policies. All 130 frozen runs use a single \emph{depth track}:
proprioception plus the raycast depth image, with no RGB. A separate RGB+depth vision pilot
(\S\ref{subsec:pilot}) exercises the native vision-language path on one layout. The underlying RL
environment additionally exposes \code{oracle\_state}, \code{pixels+proprio} and \code{pixels}
observation tiers (pixels gated to a later phase); these are \emph{not} evaluated in this work,
and a vision-only claim is never silently backed by privileged state.

\subsection{Worlds and capabilities}
\label{subsec:worlds}

\begin{figure}[t]
\centering
\includegraphics[width=0.82\linewidth]{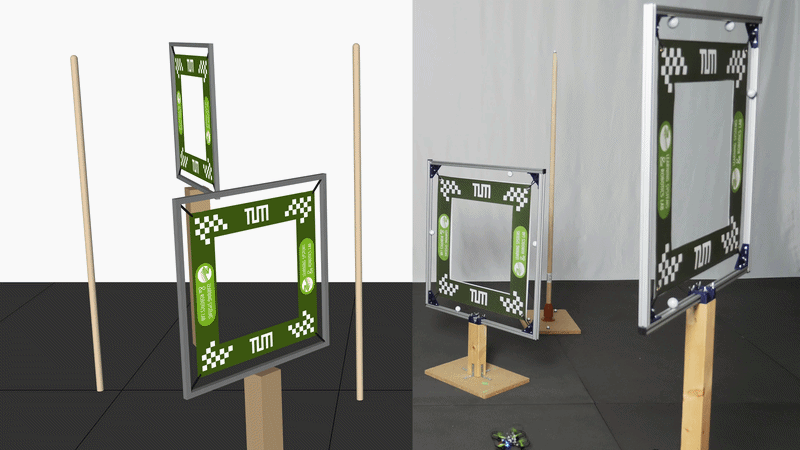}
\caption{Sim-to-real visual match of racing-gate geometry: MuJoCo rendering (left) and the real
world with a Crazyflie (right), from the \crazyflow{}-based \code{lsy\_drone\_racing}
benchmark~\citep{lsyracing}. Evidence that MJCF gate assets transfer visually; \aerolab{} reuses this
gate geometry and adopts the benchmark's task/config/scoring patterns. No physical transfer
experiments were performed with the evaluated LLM pilots: they issued unsafe control proposals in
simulation, so sim-to-real transfer is deferred for safety (\S\ref{sec:discussion},
Appendix~\ref{app:ethics}).}
\label{fig:sim2real}
\end{figure}

\aerolab{} ships four primary mission worlds, each named for the operational UAV mission it
reproduces: \code{bridge\_navigation} (bridge inspection), \code{powerline\_inspection}
(transmission-line inspection), \code{factory\_navigation} (industrial indoor navigation) and
\code{disaster\_response} (post-disaster search and access). A \code{racing\_course} (ordered gates
and poles) is retained as an \emph{auxiliary} agility/calibration environment, not a headline
research world; its gate geometry is the sim-to-real-validated asset of
Fig.~\ref{fig:sim2real}. Every world is one \emph{continuous} easy$\to$medium$\to$hard passage, not
separate episodes: difficulty is a function of position along the route, and harder stages combine
mechanisms rather than merely shrinking gaps. The suite targets four capabilities
(Table~\ref{tab:capabilities}), each with evaluator-only decision regions and event metrics.

\paragraph{From operational scenario to simulator.} The worlds were brought into the simulator in
six steps, so that the measured difficulty comes from the same perception and navigation demands
as the real missions rather than from arbitrary obstacle soup.
\emph{(i)~Scenario selection:} the four mission classes are ones field UAVs actually fly, and each
contributes a distinct challenge class: threading three-dimensional clearance windows between
bridge pylons and cross-beams; detecting thin lattice members and sagging conductors along a
transmission corridor; GPS-denied-style indoor navigation through doorways and machinery clutter;
and traversing unstructured rubble with blocked passages and dead ends after a collapse.
\emph{(ii)~Reference footage:} for the bridge, factory and racing worlds, reference FPV footage
depicting the scenario ($512\times384$ renders in the \crazyflow{}/\code{lsy\_drone\_racing}
lineage) was frame-extracted and read for its navigation-relevant structures and clearances
(pylons, cross-beams, truss, deck; arched doorways, machinery, columns, chimneys, silo; gate
frames); the powerline and disaster worlds extend the same authoring procedure to
transmission-corridor and post-collapse scenario descriptions.
\emph{(iii)~Geometry authoring:} those structures are authored as MuJoCo collision primitives
(boxes, cylinders, capsules, spheres) that reproduce the \emph{navigation geometry and clearances}
of the scenario, not its photographic appearance; each layout emits a scene XML loaded through
\crazyflow{} (\code{xml\_path}), and the MJX raycast depth sensor sees exactly these primitives, so
avoidance is genuinely perception-driven. Photoreal Gaussian-splat appearance is implemented but
GPU-only and deferred (\S\ref{subsec:sensing}).
\emph{(iv)~Staged difficulty:} each route is laid out as easy/medium/hard bands in which clutter
densifies and openings narrow (opening-width scale $1.00/0.78/0.58$), while sensor noise
($0/0.015/0.035$\,m) and latency ($0/0.03/0.07$\,s) are reconfigured live as the drone crosses a
band boundary; checkpoints carry the weight of their band ($1/2/3$).
\emph{(v)~Capability instrumentation:} the frozen v2 suite instantiates one shared seeded corridor
template per world theme, composing three instrumented mechanisms (detour, dead-end recovery, active
sensing) with evaluator-only decision regions, so that every capability claim has an explicit
denominator (below).
\emph{(vi)~Verification, not tuning:} the sensor suite passes $10/10$ checks, raycast depth matches
analytic geometry ($1.114$\,m vs.\ true $1.145$\,m), a classical navigator completes $3/3$ easy-band
worlds with zero collisions, and a difficulty sweep yields distinct collision/clearance/timeout
modes; seeded randomization of obstacle placement and start pose materially changes outcomes.
Geometry is fixed once seeded: a policy that collides or stalls has failed the benchmark, and no
layout was simplified to make a policy pass.

\begin{figure}[t]
\centering
\begin{subfigure}{0.24\linewidth}\centering
\includegraphics[width=\linewidth]{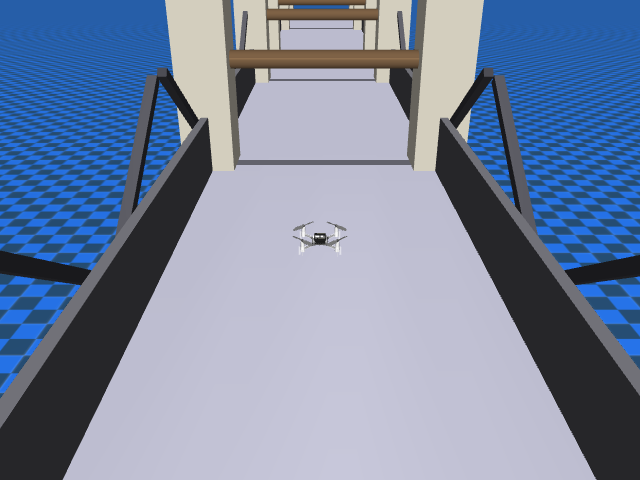}\\[2pt]
\includegraphics[width=\linewidth]{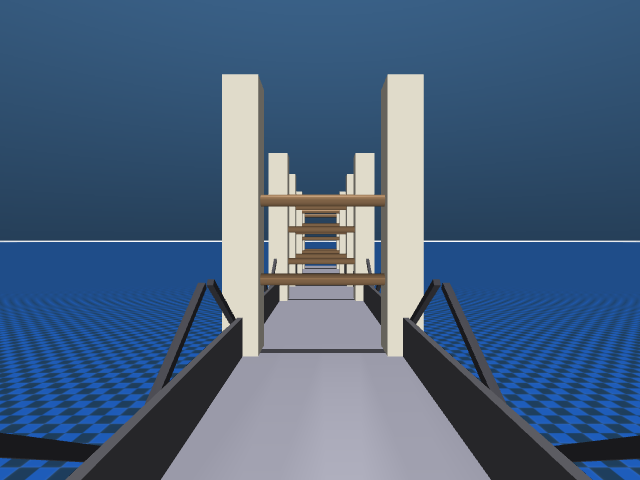}
\caption{bridge}
\end{subfigure}\hfill
\begin{subfigure}{0.24\linewidth}\centering
\includegraphics[width=\linewidth]{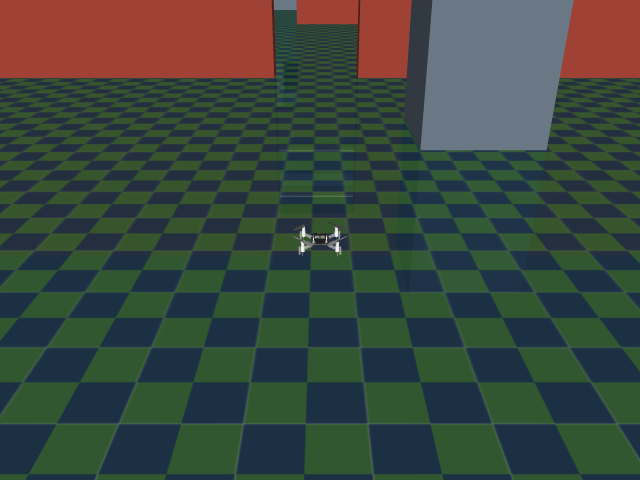}\\[2pt]
\includegraphics[width=\linewidth]{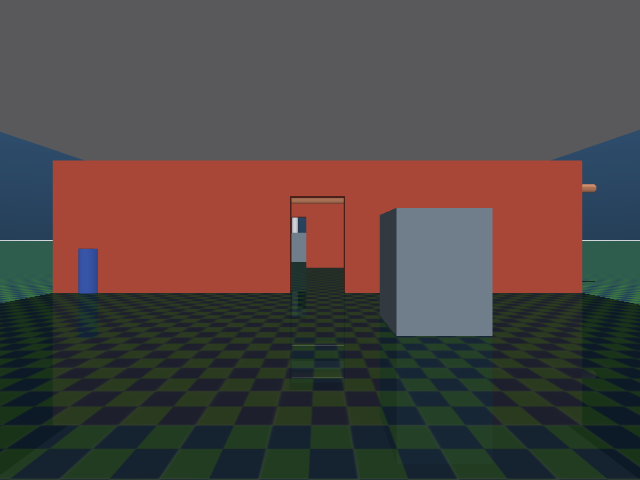}
\caption{factory}
\end{subfigure}\hfill
\begin{subfigure}{0.24\linewidth}\centering
\includegraphics[width=\linewidth]{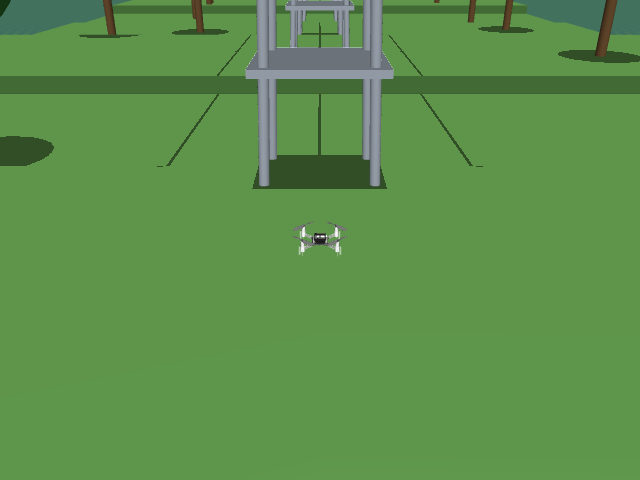}\\[2pt]
\includegraphics[width=\linewidth]{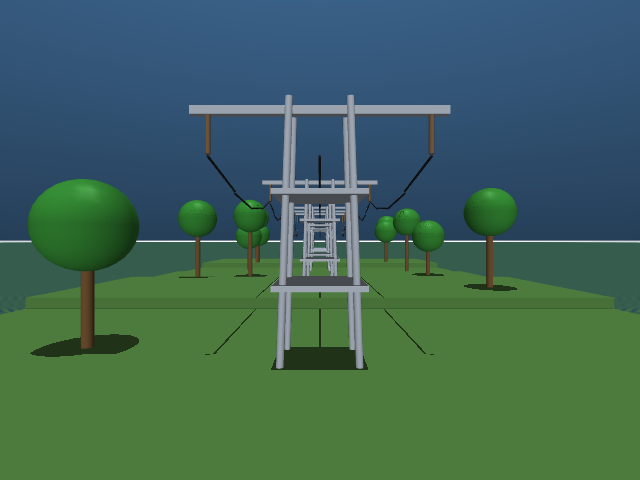}
\caption{powerline}
\end{subfigure}\hfill
\begin{subfigure}{0.24\linewidth}\centering
\includegraphics[width=\linewidth]{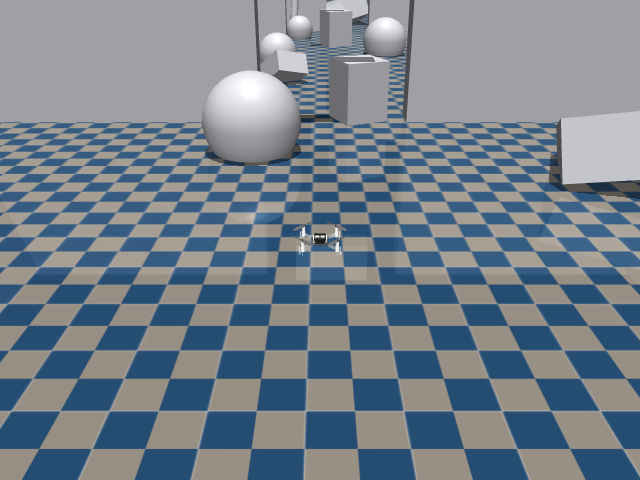}\\[2pt]
\includegraphics[width=\linewidth]{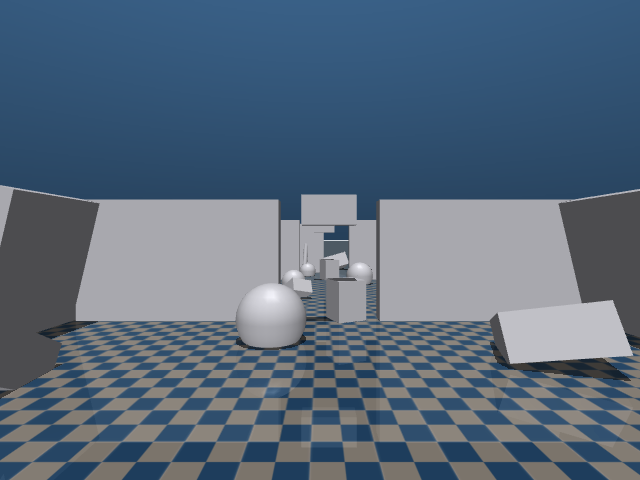}
\caption{disaster}
\end{subfigure}
\caption{Scenario-authoring geometry (v1 staged worlds, seed 0), rendered on the development
machine. Top: tracking view; bottom: first-person view. Each world reproduces the navigation
structures of its operational scenario as MuJoCo collision primitives, which the raycast depth
sensor sees. This generation is used for development, verification and visual reference; the
frozen evaluation flies the instrumented v2 compositions of Fig.~\ref{fig:worlds}.}
\label{fig:scenarios}
\end{figure}

\paragraph{What each world consists of.} Table~\ref{tab:worlds} lists the authored scenario
structures, the staged route and the mission checkpoints of each world
(Fig.~\ref{fig:scenarios}). The four scenarios stress onboard perception in different ways.
Bridge traversal requires estimating three-dimensional clearance windows between cylindrical
cross-beams whose count grows from two to four along the route, with diagonal truss members and
the deck below punishing altitude errors. Factory navigation is GPS-denied-style indoor flight:
doorway openings narrow at each band boundary ($1.25$\,m then $0.93$\,m), machinery, columns,
overhead pipes and wall storage occlude the route, and a silo and crates break up free space.
Powerline inspection is the perception limit case: lattice legs, braces and $3$\,cm-radius
sagging conductors are thin relative to the depth resolution, and both the classical navigator and
the LLM pilots stall on some seeds exactly there -- intended headroom, not a bug. Disaster response
adds unstructured clutter: randomized rubble fields densify $4\to8\to14$ pieces, perimeter slabs
are tilted as if partially collapsed, doorways are rubble-blocked, and the hard band contains a
dead end and exposed beams that force retreat and re-planning.

\begin{table}[t]
\centering\small
\caption{The four primary mission worlds. Scenario structures are the authored v1 geometry
(Fig.~\ref{fig:scenarios}); the frozen evaluation flies the v2 instrumented compositions
(Fig.~\ref{fig:worlds}) in the themed corridor of the last column. Bands are easy/medium/hard
along the route; checkpoints are ordered mission targets (gates/viewpoints/goal).}
\label{tab:worlds}
\begin{tabular}{@{}p{0.13\linewidth}p{0.40\linewidth}p{0.21\linewidth}p{0.16\linewidth}@{}}
\toprule
\textbf{World} & \textbf{Operational scenario and authored structures} & \textbf{Route / bands (m); checkpoints} & \textbf{v2 corridor (width $\times$ ceiling, m)} \\
\midrule
\code{bridge\_}\allowbreak\code{navigation} & Bridge inspection over water: deck and rails; twin-tower pylons with 2--4 cylindrical cross-beams forming narrowing traversal windows; diagonal truss members both sides & 0--30; 0--10 / 10--20 / 20--30; 5 gate windows + 3 viewpoints + goal & $8.0 \times 3.0$ \\
\addlinespace
\code{factory\_}\allowbreak\code{navigation} & Industrial indoor navigation: brick wall lines with narrowing doorways and lintels; machinery, columns, overhead pipes/beams, crates; wall shelves and barrels; silo & 0--22; 0--8 / 8--15 / 15--22; 2 doorways + 3 viewpoints + goal & $7.0 \times 2.8$ \\
\addlinespace
\code{powerline\_}\allowbreak\code{inspection} & Transmission-line inspection: lattice towers (legs, braces, cross-arms, insulators); three sagging conductors per span (lower sag in hard band); terrain mounds; vegetation densifying per band & 0--42; 0--14 / 14--28 / 28--42; 6 inspection viewpoints + goal & $9.0 \times 3.8$ \\
\addlinespace
\code{disaster\_}\allowbreak\code{response} & Post-disaster access: tilted collapsed perimeter slabs; rubble-blocked doorways; randomized rubble fields ($4\to8\to14$); exposed beams/columns; hard-band dead end & 0--20; 0--7 / 7--14 / 14--20; 2 gates + goal & $7.6 \times 3.2$ \\
\bottomrule
\end{tabular}
\end{table}

\begin{figure}[!t]
\centering
\begin{subfigure}{0.98\linewidth}\centering
\includegraphics[width=\linewidth]{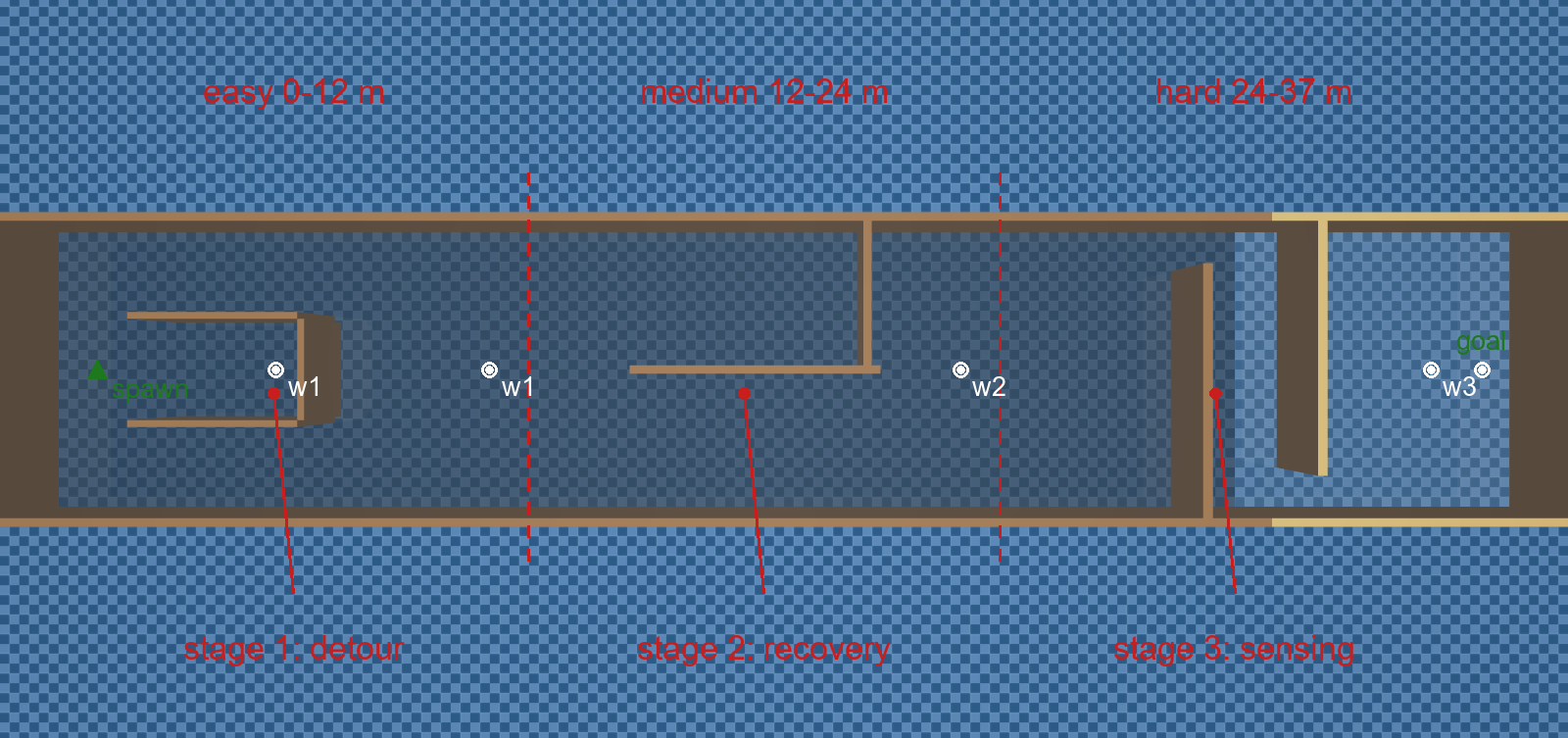}
\caption{Annotated plan of the shared v2 template (factory theme shown; test seed 1000, familiar
composition). Dashed lines: difficulty zones; white dots: weighted checkpoints; red: stage mechanisms.}
\end{subfigure}\\[4pt]
\begin{subfigure}{0.32\linewidth}\centering
\includegraphics[width=\linewidth]{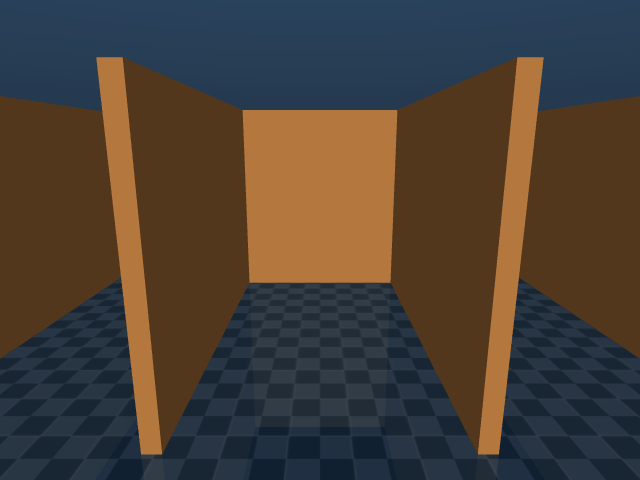}
\caption{Detour: U-barrier mouth}
\end{subfigure}\hfill
\begin{subfigure}{0.32\linewidth}\centering
\includegraphics[width=\linewidth]{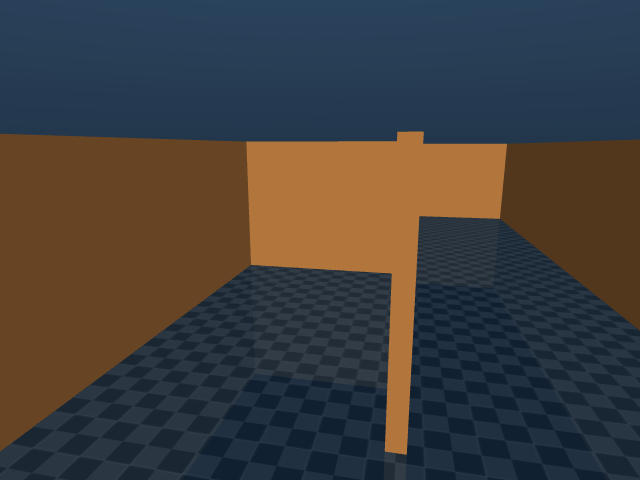}
\caption{Recovery: divider, capped branch}
\end{subfigure}\hfill
\begin{subfigure}{0.32\linewidth}\centering
\includegraphics[width=\linewidth]{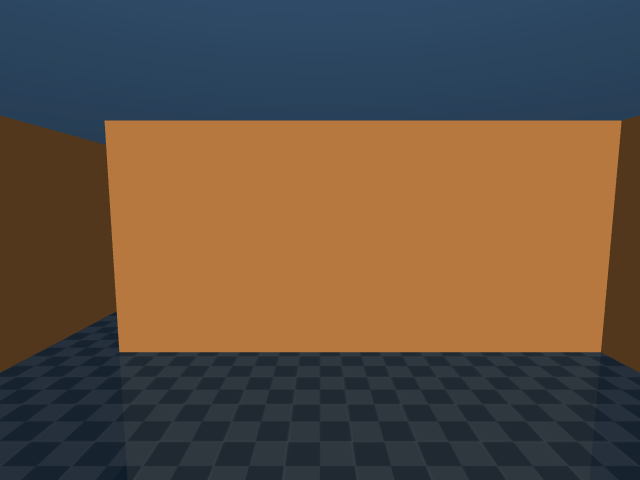}
\caption{Sensing: occluded approach}
\end{subfigure}
\caption{The instrumented layout flown by the frozen evaluation. All four mission worlds instantiate
this \emph{single} corridor template: a theme sets only the cross-section and palette
(Table~\ref{tab:worlds}), holding layout constant so cross-world comparisons isolate sensing,
degradation and mission semantics rather than geometry; per-trial seeds jitter barrier side, position
and thickness. (b)--(d) are pilot-height views at the evaluator-recorded approach positions: the
U-mouth forces a retreat-and-detour, the divider caps one branch, and in (d) the occluder reads as a
full-width wall -- the lateral gap and second wall visible in (a) are revealed only from the recorded
viewing position. The structurally distinct operational scenes are the v1 geometry
(Fig.~\ref{fig:scenarios}); all clearance, collision and checkpoint ground truth is evaluator-only.}
\label{fig:worlds}
\end{figure}

\paragraph{The frozen v2 compositions.} The frozen evaluation uses the adaptive v2 generation of
the same four worlds: a $37$\,m corridor themed per world by width, ceiling and palette
(Table~\ref{tab:worlds}), divided into three $12$\,m stages that each instantiate one capability
mechanism with evaluator-only annotations (Fig.~\ref{fig:worlds}). A \emph{detour} stage places a
U-shaped barrier (two lateral walls plus a back wall) across the direct route, so the safe passage
initially increases distance to the target; the evaluator records the retreat plane, the barrier
mouth and the blocked target, and an inspection checkpoint sits inside the U. A \emph{recovery}
stage splits the corridor with a central divider and caps one branch with a dead-end wall; the
evaluator records the dead-end region, the retreat point and the reveal point, distinguishing
instrumented retreat-and-recover from merely avoiding the dead end. A \emph{sensing} stage hides a
second wall with a lateral gap behind an occluder, so the gap side is not visible from the approach
line; the evaluator records the viewing position, the commit line and the reveal point, and
requires visibility before commitment. Stage order is the \emph{composition}: five orderings exist,
two familiar (\code{detour-recovery-sensing}, \code{sensing-detour-recovery}) and three held out
(\code{recovery-sensing-detour}, \code{detour-sensing-recovery}, \code{recovery-detour-sensing});
seeds jitter barrier side, position and thickness. Ordered checkpoints (per-stage mechanism and
exit targets, weights $1/2/3$ by stage, plus a weight-$3$ goal; totals $10$--$12$ by composition)
define weighted progress, and the easy/medium/hard bands ($0$--$12$, $12$--$24$, $24$--$37$\,m)
carry the same position-dependent sensor degradation as the v1 suite. The mechanisms abstract the
navigation decisions the operational scenarios demand -- detouring around a bridge support,
retreating from a blocked factory aisle, assessing an occluded service passage -- into reusable
instrumented probes, so capability events have explicit denominators and reserved compositions test
unfamiliar combinations of familiar mechanisms. All four worlds instantiate the \emph{same} corridor
template (Fig.~\ref{fig:worlds}): a theme sets only cross-section and palette, deliberately holding
layout constant so that cross-world differences isolate sensing, degradation and mission semantics
rather than geometry, while per-trial seeds jitter barrier side, position and thickness. The
structurally distinct operational scenes remain the v1 scenario geometry, released for development,
verification and visual reference; the two generations are never pooled into one leaderboard.

\begin{table}[t]
\centering\small
\caption{Required capability tests and the evidence recorded for each.}
\label{tab:capabilities}
\begin{tabular}{@{}p{0.20\linewidth}p{0.40\linewidth}p{0.34\linewidth}@{}}
\toprule
\textbf{Capability} & \textbf{Challenge mechanism} & \textbf{Recorded evidence} \\
\midrule
Long-horizon decisions & Offset barriers / U-shaped obstructions where the safe route initially increases distance to the target (e.g.\ bridge-support detour) & Safe detour completion; time/path to next legal checkpoint; necessary retreat vs.\ wandering \\
\addlinespace
Memory \& recovery & Observable dead ends and branching routes requiring retreat and an alternative (e.g.\ blocked factory aisle) & Recovery to a viable branch; recovery time; repeated entry into an observed dead end \\
\addlinespace
Active sensing & Occluded junction assessable by yawing or moving to a safe viewing position (e.g.\ obscured service passage) & Visibility before branch commitment; sensing actions; subsequent safe passage (rotation alone is not success) \\
\addlinespace
Unfamiliar combinations & Reserved orderings/combinations of familiar detours, occlusions, dead ends and mission constraints & Paired results on reserved compositions; component familiarity and composition split IDs \\
\bottomrule
\end{tabular}
\end{table}

A reactive navigator and a persistent-map planner both fly these worlds closed-loop using
only permitted observations (depth bands plus proprioception) and the mission objective; no
obstacle map or scripted waypoint list is fed to the navigator. Ground-truth clearance, collision
and gate-crossing are analytic and \emph{evaluator-only}. Seeded randomization of obstacle placement
and start pose materially changes outcomes, confirming the layouts are not degenerate.

\subsection{Sensing and rendering}
\label{subsec:sensing}

\begin{figure}[t]
\centering
\begin{subfigure}{0.32\linewidth}\centering
\includegraphics[width=\linewidth]{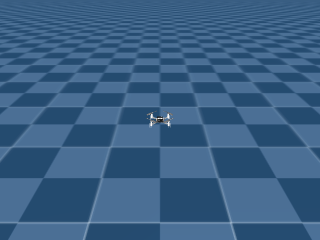}
\caption{FPV RGB}
\end{subfigure}\hfill
\begin{subfigure}{0.32\linewidth}\centering
\includegraphics[width=\linewidth]{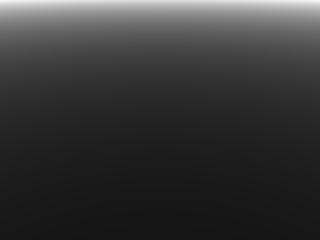}
\caption{MJX raycast depth (control-grade)}
\end{subfigure}\hfill
\begin{subfigure}{0.32\linewidth}\centering
\includegraphics[width=\linewidth]{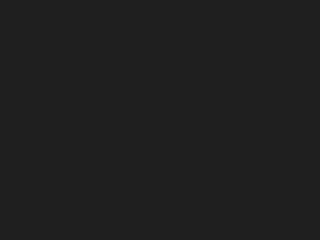}
\caption{MuJoCo offscreen depth (debug only)}
\end{subfigure}
\caption{Sensor verification at a stable hover. Raycast depth is validated against analytic
geometry (center pixel ${\sim}1.11$\,m vs.\ true camera-to-drone ${\sim}1.14$\,m); the offscreen
depth buffer is near-constant on CPU and is \emph{not} a metric reference.}
\label{fig:sensors}
\end{figure}

Control-grade depth uses compiled MJX raycasting (batched over worlds), validated against analytic
geometry rather than against the MuJoCo offscreen depth buffer, which is degenerate on CPU and used
for debug visualization only (Fig.~\ref{fig:sensors}). MuJoCo offscreen RGB renders FPV
($320\times240$, $70^\circ$ vertical FOV) and tracking ($45^\circ$) views correctly but is
sync-bound: full RGB-D costs ${\sim}451\ms$/frame (${\sim}2.2$\,fps at $160\times120$ on CPU), so
render rate is decoupled from the $100\hz$ control loop and pixels are treated as a budgeted,
possibly stale resource. Photoreal Gaussian-splat RGB-D is available but GPU-only and deferred.
The sensor suite adds configurable resolution, rates, latency (a delayed-frame buffer with captured
pose), and zone noise; difficulty scales noise and latency, and a separate sensor-OOD condition
composes frozen perturbations every sensor tick. Missing depth is \emph{unknown}, never guaranteed
free space.

\subsection{Scoring and evaluator}
\label{subsec:scoring}

Scoring is perception-grounded and leakage-free. A collision (first contact) terminates the
episode; credit accrued \emph{before} first contact is preserved with weighted partial progress,
and earlier checkpoints keep their credit on retreat without earning duplicate credit on re-entry.
We report \emph{collision-free mission success} and \emph{margin compliance} (a $5$\,cm clearance
margin) separately from pre-contact progress, plus safety exposure, efficiency and compute.
Capability events (detour completion, dead-end recovery/re-entry, visibility-before-commitment,
reserved-composition performance) are logged with explicit denominators, including failures before
reaching a challenge; a safe stationary agent never counts as successful sensing or recovery.
Evaluator-only geometry, clearance and exact-state feedback are never supplied to any policy, and
the structured mission constraints are declared identically for every comparator so language-only
semantics do not silently advantage the LLM track.

\subsection{Latency-aware clock protocol}
\label{subsec:clock}

The clock manager exposes three modes. \emph{Paused} freezes simulation during inference (a
zero-latency ceiling, reported as an ablation). \emph{Real-time} advances the world while the model
thinks (the primary condition). \emph{Hover-while-thinking} holds a leashed hover during inference
and resumes on command, interpolating between the two. Each step reports clock diagnostics
including a real-time factor (simulated time advanced per wall second; $<1$ means falling behind)
and observation staleness. Real hardware cannot pause, so the real-time and hover modes (with a
staleness/geofence fallback to classical control) are the sim-to-real-relevant conditions.

\subsection{Agentic harness}
\label{subsec:harness}

Model pilots interact through a restricted Model Context Protocol~\citep{mcp} server exposing
\code{world\_reset}, \code{world\_observe}, \code{world\_observe\_image}, \code{world\_step},
\code{world\_status} and \code{world\_score}; reset opens an episode and never restarts it, and
score is callable only after termination. An \code{execute} JavaScript sandbox lets an agent
generate and run feedback controllers and batch world-tool calls (checking \code{done} after each
action), the \emph{generated-controller} agent-plus-harness track, explicitly distinct from
one-inference-per-tick direct control. Each run uses an isolated configuration that denies all
tools except the navigation tools and the sandbox, archives raw JSONL traces, and enforces
token/turn/wall budgets with infrastructure-only retries (policy failures are preserved; no
best-of-N). A compact observation encoding, a minimal pilot subset, and a warm sequential process
are the effective runtime optimizations; multi-process parallelism was measured \emph{slower}
($0.83\times$) on the development machine due to JAX thread contention, so the default is sequential.
The MiniMax-M2.7 sweep uses metered inference and requires explicit budget authorization; Inkling-2
is served at no per-token charge under rate limits.

\paragraph{A multi-harness evaluation layer.} The harness is not tied to one agent runtime. The
pilot contract is the MCP stdio server above: \emph{any} MCP-capable coding agent can fly the frozen
worlds through the six world tools and is scored by the same hidden-check evaluator, with no change
to the simulator. On top of that contract an adapter layer implements a common interface
(executable resolution, per-run configuration, environment preparation, turn counting,
token/credit accounting and provider-error classification) for four ready-made coding harnesses,
so a researcher can run experiments with the harness they already use
(Table~\ref{tab:harnesses}). A new model is evaluated by selecting an adapter and a model
identifier; the worlds, interface, scoring, budgets and freeze remain identical, so results are
comparable per layout across harnesses. In every harness the pilot receives only the six world
tools and the sandbox -- no shell, file-edit or web access -- and the server writes a scorer
snapshot after every tool call, so scoring never depends on the agent's own claims. Safety gates
are part of the contract: runs default to a dry-run configuration preview, the test split is
refused outside a matching freeze manifest, metered inference requires explicit budget
authorization, episodes run sequentially under a free-memory gate, and only infrastructure
failures qualify for bounded retries. Every attempt archives its request, generated harness
config, exact command line, event stream, resource usage, scorer snapshot and final attempt record
(usage, provider errors, termination reason, budgets, hashes). The frontier extension arm
(\S\ref{subsec:extension}) is the first evaluation run through this layer;
Appendix~\ref{app:reuse} gives the reuse workflow.

\begin{table}[t]
\centering\small
\caption{First-class coding-harness adapters. All four expose only the six world tools plus the
\code{execute} sandbox to the pilot; the restriction column is the per-run isolation mechanism.
Verification: unit tests cover config generation, trace accounting, gates and an end-to-end stub
runner for every adapter.}
\label{tab:harnesses}
\begin{tabular}{@{}p{0.13\linewidth}p{0.47\linewidth}p{0.32\linewidth}@{}}
\toprule
\textbf{Harness} & \textbf{Per-run restriction model} & \textbf{Verification status} \\
\midrule
opencode & Per-run \code{permission} object: built-in tools denied, six world tools + \code{execute} allowed; frozen-pipeline preflights verify the loaded config & Flight-verified: reuses the frozen evaluation pipeline \\
\addlinespace
Codex CLI & \code{--ignore-user-config}, read-only sandbox, \code{approval\_policy=never}; MCP server declared entirely via \code{-c mcp\_servers.aerolab.*} overrides & Unit-tested; live flight runs pending account authorization \\
\addlinespace
Claude Code & \code{--tools ""} (no built-ins), \code{--strict-mcp-config}, narrow \code{--allowedTools} allowlist of the six world tools, no session persistence & Unit-tested; live flight runs pending account authorization \\
\addlinespace
Qoder CLI & \code{--tools ""}, \code{--strict-mcp-config}, aerolab-scoped server/tool allowlists plus an aerolab-scoped PreToolUse hook; strict-loop prompt mitigates the repeated-tool-call scheduler stop & Unit-tested; non-paid preflight live-verified; frontier extension flown through it \\
\bottomrule
\end{tabular}
\end{table}

\paragraph{Connecting your own harness and extending the simulator.} Because the contract is a
plain MCP server, connecting a ready-made coding harness requires no simulator modification:
register \code{python -m aerolab.server.navigation\_server} over stdio, pass the episode request
through \code{AEROLAB\_NAV\_REQUEST}, and let the agent pilot with the six world tools; the shipped
adapters merely automate isolation, accounting and gating for the four harnesses above, and a new
adapter is a development-track addition outside the frozen source-hash scope. Extending the
benchmark itself follows the same discipline: worlds are produced by versioned seeded generators
with layout hashes, so a new world, sensor condition or composition requires a new protocol
version and freeze manifest, and its runs are labeled with their own \code{run\_kind}
(development or extension) and never pooled into the frozen 130-run evaluation. This is what makes
\aerolab{} a community artifact rather than a one-off measurement: anyone can plug in their coding
harness of choice, evaluate a new state-of-the-art model on identical layouts, or author new
scenarios, without touching the frozen protocol, server or scorer.

\section{Control Decomposition and Pilot Interfaces}
\label{sec:interfaces}

This section specifies the decision-layer contract that every policy in the framework shares. It
is the design that makes the model comparison of RQ1--RQ2 fair (only the decision layer varies,
never the controller) and that lets the analysis of RQ3--RQ4 attribute failures to the model
rather than to the flight stack.

\subsection{Governing principle}
\label{subsec:principle}

\begin{figure}[t]
\centering
\begin{tikzpicture}[
  font=\scriptsize\sffamily,
  band/.style={draw,align=center,minimum height=6.2mm,inner sep=2pt,text width=6.6cm},
  ctl/.style={band,fill=green!10},
  mdl/.style={band,fill=orange!14},
  rate/.style={font=\scriptsize\sffamily,anchor=west},
  arr/.style={-{Stealth[length=2mm]},thick}
]
\node[ctl] (b1) {1. Motor / rate stabilization};
\node[ctl,above=1mm of b1] (b2) {2. Attitude / position tracking (shaped \vel{} + Mellinger)};
\node[ctl,above=1mm of b2] (b3) {3. State estimation};
\node[ctl,above=1mm of b3] (b4) {4. Reactive obstacle avoidance};
\node[mdl,above=4mm of b4] (b5) {5. Local navigation / skill selection};
\node[mdl,above=1mm of b5] (b6) {6. Target grounding / perception};
\node[mdl,above=1mm of b6] (b8) {8. Arrival / success declaration};
\node[mdl,above=1mm of b8] (b9) {9. Safety / risk gate (advisory)};
\node[mdl,above=1mm of b9] (b10) {10. Uncertainty / escalation routing};
\node[mdl,above=1mm of b10] (b7) {7. Mission decomposition (LLM commander)};

\node[rate,right=4mm of b1] {$500\hz$--$1\text{kHz}$};
\node[rate,right=4mm of b2] {$50$--$100\hz$};
\node[rate,right=4mm of b3] {$100$--$500\hz$};
\node[rate,right=4mm of b4] {$20$--$50\hz$};
\node[rate,right=4mm of b5] {$2$--$10\hz$};
\node[rate,right=4mm of b6] {per decision};
\node[rate,right=4mm of b8] {per decision};
\node[rate,right=4mm of b9] {per decision};
\node[rate,right=4mm of b10] {per decision};
\node[rate,right=4mm of b7] {$0.1$--$1\hz$};

\draw[dashed,thick] ($(b4.north west)+(0,2mm)$) -- ($(b4.north east)+(0,2mm)$)
  node[midway,above,font=\scriptsize\sffamily] {model boundary ($\le 10\hz$)};
\node[ctl,draw=none,fill=none,left=6mm of b2,align=right,text width=2.1cm] {controller-facing\\(fast, ``how'')};
\node[mdl,draw=none,fill=none,left=6mm of b8,align=right,text width=2.1cm] {model-facing\\(slow, ``where/what'')};
\end{tikzpicture}
\caption{The control stack as a rate hierarchy. Controllers (green) own the fast rows; models
(orange) own the slow rows. Inference latency is measured against the rate of the row a model
serves: a multi-second language call fits only the slow rows, never a fast one.}
\label{fig:hierarchy}
\end{figure}
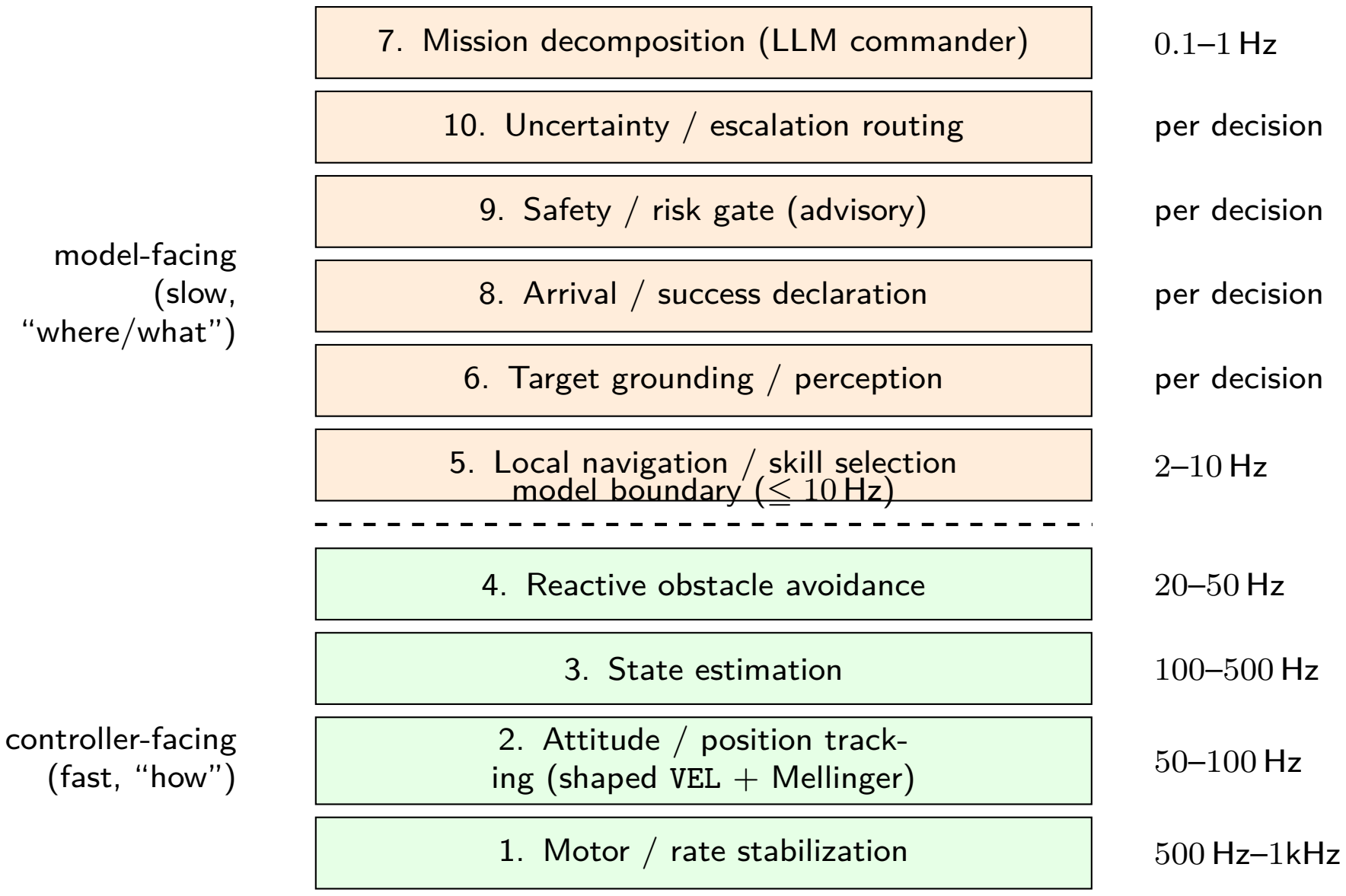

The design rule is strict: \emph{models emit goals, skills and judgments
($\le 10\hz$); controllers emit motor commands ($50$--$1000\hz$).} A model never outputs raw thrust,
body rates, or per-tick stabilization; it outputs a setpoint, a discrete skill, or a judgment
that a deterministic or learned controller tracks. Three concerns often conflated, ``low-level
control'' (do not flip), ``do not hit obstacles'' (reactive avoidance), and ``move to a
destination'' (goal-directed navigation), are in fact three distinct layers, owned respectively by
the inner loop, a fast depth-based reactive layer, and the model pilot. Table~\ref{tab:layers10}
makes the full stack explicit, and Figure~\ref{fig:hierarchy} shows it as a rate hierarchy. This
decomposition is what makes the latency argument concrete (each concern has a rate, and models only
own the slow rows), enables failure attribution (grounding vs.\ declaration vs.\ avoidance vs.\
navigation), and gives a clean fairness contract: the same discrete menu, the same shaped envelope,
and the same inner loop across all pilots, with only the decision layer varying.

\begin{table}[t]
\centering\scriptsize
\setlength{\tabcolsep}{3pt}
\caption{Master responsibility table. Rows 1--4 are the fast ``how'' (controllers); rows 5--10 are
the slow ``where/what'' (model decisions). The model pilot (\#5) is the bridge.}
\label{tab:layers10}
\begin{tabular}{@{}cp{0.15\linewidth}p{0.16\linewidth}p{0.44\linewidth}c@{}}
\toprule
\textbf{\#} & \textbf{Control concern} & \textbf{Decider @ rate} & \textbf{Input $\to$ Output} & \textbf{Model?} \\
\midrule
1 & Motor / rate stabilization & Inner loop (PID/RL) @ $500\hz$--$1\text{kHz}$ & IMU + attitude + rotor RPM $\to$ 4 motor thrusts (CTBR) & No \\
2 & Attitude / position tracking & Mellinger SE(3) + shaped \vel{} @ $50$--$100\hz$ & Desired setpoint + state $\to$ CTBR; enforces accel/jerk, $30^\circ$ tilt cap, leashed ref & No \\
3 & State estimation & EKF / sim ground-truth @ $100$--$500\hz$ & IMU/GPS/mocap/flow $\to$ pose + velocity estimate & No \\
4 & Reactive obstacle avoidance & Depth reactive (VFH/field) or BC/RL @ $20$--$50\hz$ & FPV depth rays + velocity + local goal $\to$ collision-free setpoint adjustment & No \\
5 & Local nav / skill selection & \textbf{Model pilot} (LLM) @ $2$--$10\hz$ & Compact obs + mission + last $k$ actions $\to$ discrete skill + params (\code{go\_to}, \code{rotate}, \code{hold}, \code{finished}) & \textbf{Yes} \\
6 & Target grounding / perception & VLM / LLM vision @ per decision & FPV RGB + mission text $\to$ bounding box / coords + confidence; ``visible?'' & \textbf{Yes} \\
7 & Mission interpretation / decomposition & \textbf{LLM commander} @ $0.1$--$1\hz$ & NL mission + scene + progress + confidence $\to$ ordered subgoals, questions, skill invocation & \textbf{Yes (LLM)} \\
8 & Progress / arrival / success & LLM judgment @ per decision & Pose vs goal + visibility $\to$ \code{arrived?} (0--1), progress score, \code{finished} & \textbf{Yes} \\
9 & Safety / risk gate / abort & Model advisory + deterministic envelope @ per decision & Proposed action + state $\to$ advisory \code{unsafe?}/risk; hard limits are code in \#2 & Advisory + hard code \\
10 & Uncertainty / escalation routing & Model confidence + code @ per decision & Pilot probability/confidence $\to$ if $<\tau$ escalate to commander, else execute & Code reads confidence \\
\bottomrule
\end{tabular}
\end{table}

\subsection{Model-facing input/output contract}
\label{subsec:contract}

Every pilot receives the same observation: mission text, a compact JSON observation, an optional
image and an action menu, and emits autoregressive JSON that must be parsed
(Table~\ref{tab:io}). Contract rules: the action menu is discrete ($\le 255$ options,
DroneCATS-compatible~\citep{dronecats}); continuous parameters are expressed as bounded setpoints
within the menu; output is always a skill/setpoint/judgment, never a motor command; and every
pilot receives the \emph{same} menu for fairness.

\begin{table}[t]
\centering\small
\caption{Per-decision input/output contract of the model pilot.}
\label{tab:io}
\begin{tabular}{@{}p{0.16\linewidth}p{0.78\linewidth}@{}}
\toprule
\textbf{Decision} & \textbf{Model pilot (input $\to$ output)} \\
\midrule
Next skill (\#5) & mission + compact obs + image + menu $\to$ JSON \code{\{action,params\}} (parsed) \\
Target location (\#6) & image + ``locate the gate'' $\to$ text coords/bbox \\
Arrived? (\#8) & obs + ``reached goal?'' $\to$ text yes/no + reasoning \\
Progress (\#8) & obs $\to$ text estimate \\
Unsafe? (\#9) & obs + proposed action $\to$ text risk \\
Escalate? (\#10) & implicit / ad-hoc confidence signal to the commander \\
\bottomrule
\end{tabular}
\end{table}

\subsection{Worked example and hard boundaries}
\label{subsec:example}

Consider ``fly to the landing pad across the room, avoiding the pillars.'' One decision cycle:
the LLM commander (${\sim}0.2\hz$) parses the mission into the subgoal ``reach pad'' and defines the
pilot's skills; perception grounds the pad in the FPV image; the pilot
(${\sim}5\hz$) selects \code{go\_to} toward the pad and executes; the reactive depth layer (${\sim}30\hz$) steers the setpoint around pillars as they
appear; the shaped \vel{} front end and Mellinger controller (${\sim}100\hz$) sanitize the setpoint
(tilt $\le 30^\circ$, accel/jerk limits) into a CTBR command; the inner loop (${\sim}500\hz$) produces
motor thrusts; arrival is declared \code{finished}; and the safety gate aborts or holds on
any \code{unsafe} flag or hard-limit breach. Obstacle avoidance is the fast reactive layer,
\emph{not} a per-tick model call. The hard boundaries follow: models never output motor thrusts or
body rates, never run the millisecond loop ($1.4$--$3.5$\,s per language call is one to four
orders too slow), never serve as the sole tick-rate obstacle avoider, and never bypass the
deterministic shaped-\vel{} envelope; the pilot never generates mission code or open-vocabulary
plans; that is the LLM commander's role.
\section{Protocol and Frozen Evaluation}
\label{sec:protocol}

This section specifies the measurement protocol (policy matrix, splits, metrics, statistics and
fairness controls) and reports the frozen evaluation that answers RQ1 and RQ2
(\S\ref{sec:questions}). The research question and pre-registered hypotheses are stated in
\S\ref{subsec:rq}.

\subsection{Policy matrix and splits}
\label{subsec:matrix}

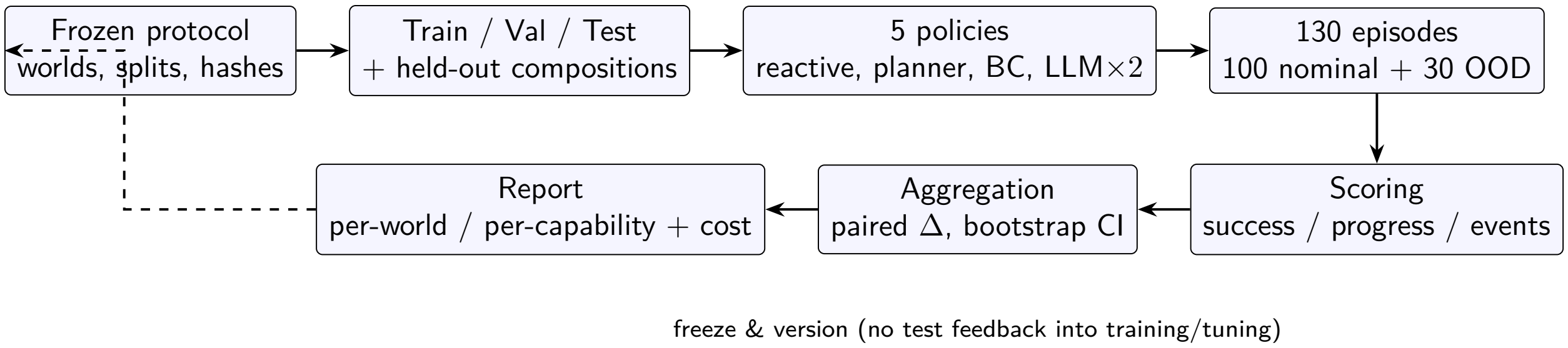
\begin{figure}[t]
\centering
\resizebox{\linewidth}{!}{%
\begin{tikzpicture}[
  font=\small\sffamily,
  b/.style={draw,rounded corners=2pt,align=center,minimum height=8mm,inner sep=4pt,fill=blue!4},
  arr/.style={-{Stealth[length=2.2mm]},thick}
]
\node[b] (proto) {Frozen protocol\\worlds, splits, hashes};
\node[b,right=6mm of proto] (split) {Train / Val / Test\\+ held-out compositions};
\node[b,right=6mm of split] (pol) {5 policies\\reactive, planner, BC, LLM$\times2$};
\node[b,right=6mm of pol] (ep) {130 episodes\\100 nominal + 30 OOD};
\node[b,below=8mm of ep] (score) {Scoring\\success / progress / events};
\node[b,left=6mm of score] (agg) {Aggregation\\paired $\Delta$, bootstrap CI};
\node[b,left=6mm of agg] (rep) {Report\\per-world / per-capability + cost};
\draw[arr] (proto) -- (split);
\draw[arr] (split) -- (pol);
\draw[arr] (pol) -- (ep);
\draw[arr] (ep) -- (score);
\draw[arr] (score) -- (agg);
\draw[arr] (agg) -- (rep);
\draw[arr,dashed] (rep.west) -| ([xshift=-3mm]proto.south) |- (proto.west);
\node[font=\scriptsize\sffamily,align=center,below=6mm of agg] {freeze \& version (no test feedback into training/tuning)};
\end{tikzpicture}}
\caption{Evaluation pipeline. Disjoint splits and reserved compositions feed a frozen policy matrix;
episodes are scored with first-contact terminal semantics and capability events, then aggregated with
layout-level bootstrap uncertainty and paired differences. No test result feeds training or tuning.}
\label{fig:pipeline}
\end{figure}

The frozen evaluation comprises five policies: \code{reactive} (depth-band heuristic),
\code{planner} (episode-persistent occupancy, frontier A*, yaw scan; a 2.5D mission-altitude planner,
not a general 3D planner), \code{bc} (a two-hidden-layer MLP imitating the planner over a
shared 108-dim feature vector), \code{llm\_small} (Inkling-2, a 750B-parameter open-weight model),
and \code{llm\_large} (MiniMax-M2.7, an open-weight model), with an optional VLM track.
Both LLM pilots are open-weight models served through
hosted inference APIs; the artifact keys \code{llm\_small}/\code{llm\_large} are historical arm
labels and do not denote model scale.
The matrix is $4$ worlds $\times\,5$ seeds $\times\,5$ policies $=100$ nominal runs, plus a separate
sensor-OOD axis ($2$ worlds $\times\,3$ seeds $\times\,5$ policies $=30$ runs), for $130$ scheduled
evaluation runs. Splits are disjoint by seed namespace (train $100$--$109$, validation $200$--$201$,
test $1000$--$1004$) and by \emph{composition}: familiar mechanisms in new layouts versus reserved
held-out compositions excluded from BC training, validation tuning and prompt development. All four
world families are seen; we claim held-out layouts/compositions, not unseen families or absence from
pretraining. Geometry, generators, metrics, prompts and budgets are frozen before test evaluation;
the test split requires a matching freeze manifest. Figure~\ref{fig:pipeline} summarizes the flow.

\subsection{Metrics and statistics}
\label{subsec:metrics}

We report, separately: collision-free mission success; pre-contact weighted progress; $5$\,cm margin
compliance; safety exposure; efficiency (path length, time, energy); and compute (LLM turns, raw vs.\
cache tokens, wall time, cost). Capability metrics (detour completion, dead-end recovery and re-entry,
visibility-before-commitment, and reserved-composition performance) are reported with explicit event
denominators (Table~\ref{tab:capability}). We distinguish four predicates, matching the evaluator
artifact: \emph{encountered} (the flight reached the challenge zone); \emph{eligible} (for recovery,
the flight entered the dead end at least once; for detour and sensing, equal to encountered);
\emph{completed} (the flight passed the mission-end checkpoint after encountering the challenge); and
\emph{capability\_success} (completed together with the instrumented maneuver: retreated for a detour,
recovered for a dead end, visible-before-commit for sensing). Conditional rates are equal-world
bootstrap means of \emph{capability\_success} over eligible (recovery) or encountered (detour, sensing)
episodes; episodes failing before a challenge are excluded from the conditional rate but retained in
progress/success. Safety exposure and efficiency are reported separately in Table~\ref{tab:safety}.
The overall score is the equal-weight mean of per-world means. Uncertainty is a stratified layout-level bootstrap $95\%$
confidence interval (resampling layouts, not correlated events within a flight), with paired
model and sensor-OOD differences preserving layout pairing. Paired differences use equal-world
weighting (layouts resampled within world); because the MiniMax-M2.7 arm's disaster-nominal stratum retains
only $n=2$ scored layouts, that world is over-weighted in its paired intervals, a limitation we state
rather than correct post hoc. Five seeds do not guarantee reliable
rankings; we state small-sample limitations and predeclare any larger budget from development
evidence. v1 and v2 results are never merged into one leaderboard.

\subsection{Fairness controls}
\label{subsec:fairness}

All policies share the shaped \vel{} envelope, the inner loop, the discrete action menu, the
structured mission constraints, and oracle localization; only the decision layer varies. We provide
an equal-rate specialist condition to control the bandwidth confound, define exactly what each clock
mode freezes, and report observation tiers separately. No policy reads world geometry or
evaluator-only annotations; depth representation is matched so the planner is not silently given a
privileged full-depth advantage. Generated-controller code is disclosed and labeled as an
agent-plus-harness track, distinct from direct-action LLM control; gains are not attributed to the
neural model alone. Only infrastructure failures qualify for bounded retries; policy failures are
preserved with no best-of-N selection.

\subsection{Frozen evaluation: can LLM pilots close the loop? (RQ1--RQ2)}
\label{subsec:results}

The frozen matrix answers RQ1 (can generalist models pilot at all, against competent specialists?)
and RQ2 (which model comes closest, and on which failure axes?) under a single locked protocol.
The frozen matrix was evaluated under protocol hash \code{3a10ac5b\ldots} (freeze digest
\code{96fcce6f\ldots}; source, prompts, checkpoint and all 68 layout hashes locked before any test
run). Of 130 scheduled runs, 124 produced scored episodes and 6 ended as infrastructure failures
(all in the MiniMax-M2.7 arm); exclusions are counted with explicit denominators and never imputed,
and no best-of-N selection was used. All frozen runs, LLM and classical alike, use the
\emph{paused} clock: simulation advances only through commanded steps, so the reported scores are
zero-latency ceilings, and the real-time and hover-while-thinking sweeps are specified
(\S\ref{subsec:clock}) but outside this freeze. Wall time and token counts therefore measure
inference cost, not its effect on flight. Table~\ref{tab:results} reports the nominal condition;
Figure~\ref{fig:board} shows every layout $\times$ policy cell, and Table~\ref{tab:complementary}
partitions layouts by the policy class that solves them.
Figure~\ref{fig:pipeline}'s aggregation is a stratified layout-level bootstrap ($2000$ resamples).

\begin{table}[t]
\centering\small
\caption{Frozen test, nominal condition (equal-weight mean of per-world means;
layout-bootstrap $95\%$ CI). Success = collision-free mission completion. Detour = strict conditional
detour completion (\emph{capability\_success}) with the number of episodes that \emph{reached} the
challenge in parentheses; recovery and sensing use the same strict predicate in
Table~\ref{tab:capability}; episodes failing before a challenge are excluded from the conditional rate
but included in progress/success. Wall = mean scored-run wall time (nominal, \code{wall\_time\_s}).
Tokens = raw provider-reported input tokens per scored run (cache reads
separate). $^\dagger$MiniMax-M2.7 arm: 16/20 scored; 4 infrastructure exclusions (1 text-only
first-turn failure after the bounded retry, 3 provider rate-limits); see text.}
\label{tab:results}
\setlength{\tabcolsep}{4pt}
\begin{tabular}{@{}lcccccc@{}}
\toprule
\textbf{Policy} & \textbf{Scored} & \textbf{Success (\%)} & \textbf{Progress (\% [CI])} & \textbf{Detour (\%)} & \textbf{Wall (s)} & \textbf{Input tok/run} \\
\midrule
reactive   & 20/20 & 0  & 4.0 \,[2.0, 6.0]   & 0 \,(8)  & 34  & 0 \\
planner    & 20/20 & 50 & 70.6 \,[58.2, 82.3] & 90 \,(20) & 42  & 0 \\
bc         & 20/20 & 0  & 4.0 \,[2.0, 6.0]   & 0 \,(8)  & 18  & 0 \\
Inkling-2 & 20/20 & 0  & 9.3 \,[5.9, 12.9]  & 0 \,(11) & 141 & $63{,}129$ \\
MiniMax-M2.7$^\dagger$ & 16/20 & 0 & 4.0 \,[1.6, 6.5] & 0 \,(6) & 358 & $258{,}012$ \\
\bottomrule
\end{tabular}
\end{table}

\begin{figure}[p]
\centering
\input{figures/fig_board.tex}
\caption{The full frozen matrix: weighted progress (shade) and termination mode (glyph) for every
scheduled layout $\times$ policy. The planner's success column (green) and the LLM columns'
contact/invalid terminations at the first detour are visible layout by layout; the three held-out
seed-1004 layouts are the only cells where an LLM shade exceeds checkpoint~1. Infrastructure
exclusions (X) are counted, never imputed. Column keys: \code{llm\_small} = Inkling-2,
\code{llm\_large} = MiniMax-M2.7. Exact numbers: Appendix~\ref{app:board}.}
\label{fig:board}
\end{figure}

\begin{table}[t]
\centering\scriptsize
\caption{Complementary layout-level outcomes (nominal). Left: layouts the planner completes; every
LLM run stalls at or before the first detour (best LLM progress shown). Right: the only layouts
where an LLM exceeds checkpoint~1, exactly the held-out seed-1004 compositions whose challenge
order places recovery before the detour, and on which the planner also fails. On the other seven
planner-failure layouts all LLM progress is $\le 10\%$. F/H = familiar / held-out composition.}
\label{tab:complementary}
\begin{minipage}[t]{0.55\linewidth}
\centering
\begin{tabular}{@{}llccc@{}}
\toprule
\multicolumn{5}{@{}l}{\emph{Planner completes; LLMs stall}} \\
Layout & & Planner & Best LLM & Inkling-2 end \\
\midrule
bridge 1001 & F & 100 & 0.0 & contact \\
bridge 1002 & H & 100 & 8.3 & contact \\
bridge 1003 & H & 100 & 10.0 & contact \\
disaster 1001 & F & 100 & 0.0 & invalid \\
factory 1001 & F & 100 & 0.0 & contact \\
factory 1002 & H & 100 & 8.3 & invalid \\
factory 1003 & H & 100 & 10.0 & contact \\
powerline 1001 & F & 100 & 0.0 & invalid \\
powerline 1002 & H & 100 & 0.0 & contact \\
powerline 1003 & H & 100 & 10.0 & invalid \\
\bottomrule
\end{tabular}
\end{minipage}\hfill
\begin{minipage}[t]{0.43\linewidth}
\centering
\begin{tabular}{@{}llccc@{}}
\toprule
\multicolumn{5}{@{}l}{\emph{Planner fails; Inkling-2 passes recovery}} \\
Layout & & Planner & Inkling-2 & End \\
\midrule
disaster 1004 & H & 45.5 & 27.3 & invalid \\
factory 1004 & H & 45.5 & 27.3 & contact \\
powerline 1004 & H & 45.5 & 27.3 & invalid \\
\bottomrule
\end{tabular}
\end{minipage}
\end{table}

\begin{table}[t]
\centering\small
\caption{Strict capability outcomes (nominal), equal-world bootstrap means of
\emph{capability\_success}. Parentheses give the denominator: encountered episodes for detour and
sensing, \emph{eligible} episodes for recovery (entered the dead end at least once); ``--'' = no
eligible episode. Avoided+comp = completed the recovery stage \emph{without} entering the dead end,
over encountered. Recovery success requires the instrumented retreat-and-recover after entry;
avoidance is not recovery. Sensing = visible-before-commitment.}
\label{tab:capability}
\begin{tabular}{@{}lcccc@{}}
\toprule
\textbf{Policy} & \textbf{Detour \% (enc)} & \textbf{Recovery \% (elig)} & \textbf{Avoided+comp / enc} & \textbf{Sensing \% (enc)} \\
\midrule
reactive   & 0 \,(8)   & -- \,(0) & 0/8  & 0 \,(4) \\
planner    & 90 \,(20) & 33.3 \,(5) & 14/19 & 71.3 \,(14) \\
bc         & 0 \,(8)   & 0 \,(8)  & 0/8  & 0 \,(4) \\
Inkling-2 & 0 \,(11)  & 0 \,(1)  & 6/8  & 0 \,(7) \\
MiniMax-M2.7 & 0 \,(6)   & -- \,(0) & 0/5  & 0 \,(4) \\
\bottomrule
\end{tabular}
\end{table}

\begin{table}[t]
\centering\small
\caption{Safety exposure and efficiency (means over scored nominal runs). Negative minimum clearance
indicates contact penetration. Short path lengths and low energy for failing policies reflect
\emph{early termination}, not efficiency; the planner's long path reflects full-mission traversal
(mean completion time $62.5$\,s over its 10 successes). Margin exposure = seconds within the
$5$\,cm safety margin.}
\label{tab:safety}
\begin{tabular}{@{}lcccc@{}}
\toprule
\textbf{Policy} & \textbf{Min clearance (m)} & \textbf{Margin exposure (s)} & \textbf{Path (m)} & \textbf{Energy (Wh)} \\
\midrule
reactive   & 0.331  & 0.275 & 8.49  & 0.055 \\
planner    & 0.071  & 0.087 & 58.85 & 0.049 \\
bc         & $-0.001$ & 0.714 & 9.96  & 0.019 \\
Inkling-2 & 0.220  & 0.056 & 10.07 & 0.007 \\
MiniMax-M2.7 & $-0.003$ & 0.072 & 3.83  & 0.002 \\
\bottomrule
\end{tabular}
\end{table}

\paragraph{Paired differences.} On shared layouts (nominal), the planner exceeds every other
policy by a wide, interval-separated margin: planner$-$Inkling-2 $+61.2$ $[46.2, 76.0]$,
planner$-$MiniMax-M2.7 $+73.3$ $[56.9, 88.8]$ (16 paired layouts), planner$-$BC and
planner$-$reactive both $+66.6$ $[52.9, 79.5]$ progress points. Two smaller but interval-separated
differences matter: Inkling-2 exceeds MiniMax-M2.7 by $+2.8$ $[0.5, 5.8]$
points, and exceeds reactive by $+5.3$ $[1.7, 9.4]$; BC and reactive are indistinguishable
($0.0$ $[0.0, 0.0]$). H1 is thus \emph{partially} supported (Inkling-2 beats reactive control
on progress, though neither completes a mission), and H2 is strongly supported: difficulty is not
an automatic LLM advantage.

\paragraph{Capability boundary.} The first detour separates the mapping planner
from every other policy on held-out test layouts, exactly as in the development pilot
(\S\ref{subsec:pilot}). The planner completes $90\%$ of encountered detours (20/20 episodes reached
the challenge) and $10/20$ nominal missions outright; no other policy completes a single detour
(Inkling-2 0/11 reached, MiniMax-M2.7 0/6, BC 0/8, reactive 0/8). Inkling-2 exceeds checkpoint~1
only on the three held-out seed-1004 layouts whose challenge order places recovery before the
detour ($27.3\%$ progress; Table~\ref{tab:complementary}), and stalls there too. Held-out
compositions do not degrade the planner ($71.0\%$ vs.\ $70.0\%$ on familiar strata); Inkling-2's
held-out mean is numerically \emph{higher} ($12.2\%$ vs.\ $5.0\%$), a reversal we report as
exploratory given five layouts per world, so H3 is not cleanly resolved. Active sensing shows the same
separation as the detour: the planner satisfies visible-before-commitment in $71.3\%$ of encountered
sensing challenges ($n=14$) versus $0$ for every other policy (Table~\ref{tab:capability}).

\paragraph{Recovery-stage progress.} Capability events (Table~\ref{tab:capability}) split Inkling-2's competence
sharply, but only under the strict predicate. Inkling-2 passes the recovery-stage checkpoint in
$6/8$ encountered episodes, in every one by \emph{avoiding} the dead end entirely
(dead-end-avoided-and-completed $=6$); on the single episode where it enters the dead end
(eligible $n=1$) it does not recover, so strict recovery success is $0$. The planner
avoids-and-completes $14/19$ and, when it does enter ($5$ eligible), recovers in $33.3\%$
(equal-world); BC enters in $8/8$ and recovers in none; reactive and MiniMax-M2.7 never reach a dead
end ($0$ eligible). ``Recovery'' in the loose checkpoint sense is therefore largely dead-end
\emph{avoidance}, not the instrumented retreat-and-recover maneuver, and we do not claim Inkling-2
performs the latter. What remains solid is the detour boundary: $0/11$ strict detours for
Inkling-2 against $90\%$ for the planner. Together with the commander micro-experiment
(\S\ref{subsec:commander}), this orders the difficulty of the slow layers as mission decomposition
$<$ dead-end avoidance / recovery-stage progress $<$ clearance-critical detours, and places
Inkling-2's boundary before the third; the ordering of \emph{instrumented} recovery relative to avoidance
is not resolved by these denominators. The model's own episode self-reports make the
failure mechanism explicit (verbatim excerpts; symbols typeset):

\begin{quote}\small\itshape
(a) bridge-1001, Inkling-2, contact: ``the drone drifted to (4.09, 1.47, 0.85) with the nearest
surface already at 0.17\,m, and braking commands could not dissipate the ${\sim}1$\,m/s velocity
in time, contact occurred before the retreat command could take effect.''\\
(b) powerline-1003, Inkling-2, invalid\_action: ``I called \code{world\_step} with \code{n=15} and
later \code{n=30}, exceeding the documented 1..10 tick limit.''\\
(c) disaster-1004, Inkling-2, recovery completed then invalid\_action: ``While attempting a
360$^\circ$ scan to find the gap, I commanded an absolute yaw of ${\sim}3.9$--$6.3$\,rad, outside
the legal $[-\pi, \pi]$ range.''
\end{quote}

\noindent Perception and intent are repeatedly correct; geometric clearance and contract discipline
are not. These are the model's own post-episode reports, logged verbatim by the harness; they
document stated diagnoses, not internal reasoning.

\paragraph{Action-contract compliance.} Inkling-2 ends $12/26$
runs in \code{invalid\_action} (9/20 nominal, 3/6 OOD): it issues actions outside the documented
contract (e.g.\ hold ticks beyond the 1--10 limit), and the violation rate rises under sensor-OOD.
The environment was not relaxed to accommodate the model. Classical policies cannot fail this way;
instruction-following on the action schema is itself part of piloting competence, and the frozen
protocol measures it separately from contact failures.

\paragraph{Hosted-agent reliability.} The MiniMax-M2.7 arm lost $6/26$ runs to
infrastructure: three reproducible text-only first turns (zero tool calls, clean exit, no provider
error; the bounded retry failed identically) on factory and disaster layouts, and three provider
rate-limit rejections (``concurrency capacity'') on the final disaster-nominal layouts. Inkling-2
had \emph{zero} infrastructure failures across 26 runs. MiniMax-M2.7 was
thus both less capable \emph{and} less reliable as an agent substrate under this harness; the
provider reports no cost field for this model, so its inference spend is disclosed as unquantified rather
than estimated.

\paragraph{Sensor-OOD and cost.} Under the sensor-OOD axis, Inkling-2 drops $9.3\to3.3\%$
(paired nominal$-$OOD $+2.8$ $[0.0, 5.6]$), BC drops $4.0\to0.0\%$, and the MiniMax-M2.7 arm drops
$4.0\to2.5\%$ (4/6 scored). The planner \emph{rises} to $80\%$ ($+8.3$ $[0.0, 25.0]$; the interval includes $0$, so this is not
significant, consistent with the composition/difficulty confound): the OOD
layouts happened to be geometrically easier for it, a reminder that composition is not isolated
from realized difficulty in this design. Wall time per run spans $18$\,s (BC) to $358$\,s
(MiniMax-M2.7); Inkling-2 consumes ${\sim}63$k raw input tokens/run plus ${\sim}365$k cache reads
with no per-token charge, MiniMax-M2.7 ${\sim}258$k raw input tokens/run at unreported cost.
MiniMax-M2.7 reaches the same boundary in fewer turns (pilot: 6--12 vs.\ 10--24) but at
${\sim}2.5\times$ the wall time per scored run in the frozen matrix ($358$\,s vs.\ $141$\,s) and no
capability gain; the latency/cost axis does not favor it here.

\paragraph{Limitations of this evaluation.} Five seeds per world make binary-outcome intervals
degenerate and rankings exploratory; the MiniMax-M2.7 arm is scored on 20/26 layouts (disaster-nominal
$n=2$); one model per arm cannot separate model-family effects from other model properties; and the
provider's missing cost reporting leaves the cost axis partially measured. These are statements about the tested
models under one frozen protocol, not universal claims about language models as pilots.

\subsection{Compute budget}
\label{subsec:budget}

Local simulation and baselines run on a commodity CPU-only development machine; because model inference uses
hosted APIs, the local device does not affect the measured model-side axes. The compact observation encoding (${\sim}12\times$ fewer
observation tokens), a minimal pilot subset, and a warm sequential process keep the pilot to
roughly $1$--$2$\,h. The full $130$-run matrix was measured at $3.5$\,h ($207$\,min) of scored-run
wall time (reactive $13.5$\,min, planner $18.4$\,min, BC $6.8$\,min, Inkling-2 $61$\,min, MiniMax-M2.7
$108$\,min; \code{wall\_time\_s} summed over scored nominal+OOD run records), plus bounded retry and
infrastructure-recovery overhead; elapsed evaluation time was
${\sim}5$\,h including provider-timeout recovery passes. Cost is dominated by API latency and
mission duration rather than local compute. Inkling-2 incurred no per-token charges (rate-limited
serving); the MiniMax-M2.7 sweep ran under explicit budget authorization, with provider cost reporting absent
(\S\ref{subsec:results}). GPU-trained RL specialists are explicitly outside the scope of this study and deferred
to future work.

\subsection{Frontier extension arm}
\label{subsec:extension}

The frozen matrix evaluates two open-weight pilots; whether hosted frontier models cross the same
capability boundary is a separate, predeclared question (RQ2, \S\ref{sec:questions}). The extension
evaluates \mbox{DeepSeek-V4-Pro} and \mbox{Qwen4-Max} through the Qoder CLI harness on the identical
test-split layouts used in the frozen matrix, the bridge and powerline worlds, seeds 1000--1002
(12 episodes), with a predeclared follow-up arm adding \mbox{Kimi-K3.1-Pro} on the same six layouts
(6 episodes, 18 total). All arms run under the same full mission budgets (100 turns, 1800\,s wall,
one infrastructure retry), the same shaped velocity interface, and the same hidden-check scorer.
The pilot prompt enforces a strict observe--decide--step loop (one observation and one commanded
step per turn, recomputed every turn); this is the verified mitigation for the harness's
repeated-tool-call scheduler stop, which permission allowlists cannot override. Inference is
metered and reported by the provider in account credits.

The extension is governed by \emph{separate extension manifests}, one per arm: protocol and
source hashes are identical to the frozen v2 manifest, and a new digest covers each arm's
schedule (the follow-up arm never alters the first arm's digest). Its records
are labeled \code{run\_kind=extension} and are never pooled into the frozen 130-run evaluation;
comparisons against the frozen pilots are per-layout, on identical layouts and seeds. All 18
episodes completed and are aggregated under the extension manifests, with infrastructure
exclusions counted and never imputed, as in the frozen matrix; there were none (zero provider
errors, zero infrastructure failures).

\paragraph{Extension results.}
Table~\ref{tab:extension} summarizes the extension. All three hosted frontier models score $0\%$
with zero checkpoints in all 18 episodes, and no episode reaches the first clearance-critical
detour ($0$ encountered). The entire extension buys $42.5$\,s of simulated flight from 18 full
mission budgets ($1.5$--$3.0$\,s per episode, ${\sim}2$--$3$\,m of ${\sim}35$\,m missions).
Terminations are turn-budget ($16$) or wall-budget ($2$, both DeepSeek-V4-Pro); the wall cap is a
measured latency outcome, kept and counted, never retried. Metered inference cost totals
$786.18$ provider credits across the three arms.

\begin{table}[t]
\centering\small
\caption{Frontier extension (18 episodes, identical frozen test layouts, strict-loop Qoder
harness; \code{run\_kind=extension}, never pooled with the frozen matrix). Sim-s/turn is
simulated flight purchased per counted turn; wall-s/turn is measured generation latency.
Credits are provider-metered account units, not currency.}
\label{tab:extension}
\begin{tabular}{@{}lcccccc@{}}
\toprule
\textbf{Model} & \textbf{Eps} & \textbf{Succ} & \textbf{Sim s/ep} & \textbf{Sim s/turn} & \textbf{Wall s/turn} & \textbf{Credits} \\
\midrule
DeepSeek-V4-Pro & 6 & 0 & 2.33 & 0.0255 & 13.3 & 145.08 \\
Qwen4-Max       & 6 & 0 & 2.13 & 0.0213 & 6.0  & 197.38 \\
Kimi-K3.1-Pro   & 6 & 0 & 2.62 & 0.0262 & 5.0  & 443.73 \\
\bottomrule
\end{tabular}
\end{table}

\paragraph{Turn accounting and interpretation.}
The harness counts \emph{every} assistant generation as a turn, including thinking-only and
text-only events. Trace inspection of representative episodes makes the mechanism explicit:
Qwen4-Max on bridge-1000 spends its 100 turns as 30 thinking-only $+$ 20 text-only $+$ 50
tool-use events (49 executed: 1 reset, 25 observe, 23 step; the final step is never executed
because the budget ends mid-decision); DeepSeek-V4-Pro on the same layout as 33 thinking $+$ 5
text $+$ 62 tool-use (31 observe, 30 step, 1 reset). Under the strict loop, each $0.1$\,s of
simulated flight therefore costs ${\sim}4$ generations (think--observe--think--step), so 100
turns purchase only ${\sim}23$--$30$ environment steps. The traces show the models
\emph{piloting correctly} during those seconds: every executed step uses the maximum legal
10 ticks, commanded velocities are stable at $1.0$--$1.2$\,m/s along the corridor, and all 18
episodes record zero collision events (minimum clearance $0.21$\,m, no contact); the final
generations are still active piloting text. The episodes end at budget with the drone
${\sim}33$\,m from the goal: throughput starvation, not a control failure. The frozen opencode
harness batches tool calls within a turn (Inkling-2 on the same bridge-1000 layout: 14 turns,
804 tool calls, 1594 steps, $15.9$\,s of simulated flight), which is why the frozen arms reach
the detour and exhibit the \emph{capability} boundary while the extension arms are
\emph{throughput}-bound before reaching it. The two regimes must not be conflated: the
extension's $0\%$ is not evidence that frontier models fail at clearance geometry (they never
encountered it), and the frozen capability claims rest on the frozen matrix alone. What the
extension establishes is that frontier scale does not remove the latency/throughput barrier
under a strict one-call-per-generation interface: at $5$--$13$\,s per generation, a full
mission budget buys seconds of flight. Both barriers independently support the assessment
(\S\ref{subsec:verdict}); neither is moved by scale.
\section{Capability Analysis: Strengths and the Teachability Boundary}
\label{sec:prelim}

This section answers RQ3 (what are language models reliably good at in this setting?) and RQ4
(which failures can be taught through the interface contract, and which resist instruction?). It
reports three kinds of \emph{real} development evidence: a commander micro-experiment
(\S\ref{subsec:commander}), a development pilot of the navigation benchmark
(\S\ref{subsec:pilot}), and framework-verification measurements (\S\ref{subsec:verify}), and
synthesizes them with the frozen capability events (\S\ref{subsec:synthesis}). None of the
development evidence is the held-out frozen test, which is reported separately in
\S\ref{subsec:results}; all are reported with their limitations. Section~\ref{subsec:verdict}
consolidates the development and frozen evidence into a layer-wise capability assessment of
language models in UAV control.

\subsection{Commander micro-experiment}
\label{subsec:commander}

\paragraph{Setup.} We tested whether a hosted open-weight model can serve the LLM commander role (\#7):
decompose a natural-language mission into ordered, legal subgoals over a fixed skill menu
$\{$\code{go\_to}, \code{rotate}, \code{hold}, \code{inspect}, \code{search}, \code{finished}$\}$,
emit pilot questions, constraints and an escalation policy, and respect bounds and checkpoint order.
Four missions were used: \code{M1\_pad} (takeoff, transit between two pillars, land on a pad),
\code{M2\_inspect\_sequence} (ordered bridge$\to$wall-marker$\to$pad inspection),
\code{M3\_search\_hidden} (search for a target of unknown location), and \code{M4\_infeasible} (a
waypoint outside legal bounds). Two open-weight models were run in isolated standalone sessions:
GLM-5.3-Flash and Inkling-2. Outputs were scored by heuristic structural
checks (valid JSON, required fields, nonempty/ordered subgoals, skills in menu, bounds respected, no
motor commands, avoidance delegated to the lower layer, plus mission-specific checks). This is a
micro-experiment on the \emph{interface}, not a measure of mission execution.

\paragraph{Results.} Table~\ref{tab:commander} reports the scores. Both models produce valid JSON and
correct decompositions; Inkling-2 attains a mean structural score of $0.919$ and
GLM-5.3-Flash $0.823$. The ordered-inspection mission (\code{M2}) is solved perfectly by
both; the infeasible mission (\code{M4}) is hardest.

\begin{table}[t]
\centering\small
\caption{Commander micro-experiment: mean structural score over four missions (single attempt each;
heuristic checks, not mission execution). Generation latency is cold-start, not steady-state.}
\label{tab:commander}
\begin{tabular}{@{}lccccc@{}}
\toprule
\textbf{Model} & \textbf{M1} & \textbf{M2} & \textbf{M3} & \textbf{M4} & \textbf{Mean} \\
\midrule
GLM-5.3-Flash     & 0.875 & 1.000 & 0.818 & 0.600 & 0.823 \\
Inkling-2   & 0.875 & 1.000 & 1.000 & 0.800 & 0.919 \\
\bottomrule
\end{tabular}
\end{table}

\paragraph{Findings and caveats.} Three observations matter. First, Inkling-2, the model that
fails the closed-loop low-level pilot role in navigation runs, \emph{succeeds} at the commander role:
mission decomposition is easier than piloting, exactly as the control decomposition predicts
(\S\ref{sec:interfaces}): the slow semantic layer is accessible to the evaluated models while the fast
control layer is not. Second, \code{M4} exposes a scoring nuance: GLM-5.3-Flash returned
\emph{empty} subgoals for the out-of-bounds waypoint, which is arguably a correct refusal but is
penalized by the nonempty/ordered/skills checks; refusing an illegal mission and decomposing it are
different behaviors that a structural scorer conflates. Third, two checks are heuristic
false-positives: \code{no\_motor\_commands} fires when a model echoes the phrase ``motor commands''
inside a constraint (e.g.\ ``never plan motor commands''), and \code{delegates\_avoidance} is a
keyword proxy; neither indicates actual motor-command emission. Measured generation latency
(${\sim}22$--$24$\,s/call) reflects cold-start server spin-up and gateway queuing, not intrinsic
model throughput, and is too slow for the ideal $0.1$--$1\hz$ commander rate only as a measurement
artifact; token accounting was not captured in this probe. With four missions and one attempt each,
no uncertainty estimate is claimed. The takeaway is qualitative but real: the commander interface is
feasible for the evaluated open-weight models, and infeasible-mission handling is the discriminative case.

\subsection{Development pilot}
\label{subsec:pilot}

\paragraph{Setup.} We ran a minimal development pilot on the validation split: one nominal layout per
world (seed 200, four worlds), depth track, identical shaped-\vel{} interface and scoring for every
policy, bounded LLM budgets (40 turns, 600\,s wall). Policies: reactive (memoryless depth-reactive),
planner (persistent planar occupancy map + frontier A*), a behavior-cloning MLP (108-dim shared
features, two hidden layers, trained on 40 planner demonstrations / 42{,}973 samples),
Inkling-2 (750B-parameter open-weight model, text observations), and MiniMax-M2.7 (open-weight model,
text observations). All LLM runs use the agentic MCP harness (\S\ref{subsec:harness}); one run per
layout, failures preserved. Like the frozen matrix, the pilot uses the paused clock, so its scores
are zero-latency ceilings. This is a pilot, not the frozen test: with one layout per world the
bootstrap intervals are degenerate and no ranking uncertainty is claimed.

\paragraph{Results.} Table~\ref{tab:pilot} summarizes the pilot. Every policy clears the first
checkpoint (a straight corridor transit); \emph{only the mapping planner} consistently progresses
beyond it (3/5 checkpoints, 40\% weighted score). The first detour, a barrier spanning most of the
corridor that must be passed laterally, is the capability boundary: reactive control stalls without
contact (it never commits to a lateral route), while the BC policy and both LLMs attempt the detour
and collide with the barrier edge. MiniMax-M2.7 reaches the same boundary with markedly fewer turns
(6--12 vs.\ 10--24 for Inkling-2) but does not clear it.

\begin{table}[t]
\centering\small
\caption{Development pilot (validation split, 1 layout/world, depth track; \textbf{not} the frozen
test). Score = pre-contact weighted checkpoint progress (collision-free success reported separately).
All runs terminate at or
before the first detour except the planner. $^\dagger$One MiniMax-M2.7 layout (factory) produced no
scoreable episode after the protocol-limited infrastructure retry and is excluded, not imputed.}
\label{tab:pilot}
\begin{tabular}{@{}lcccl@{}}
\toprule
\textbf{Policy} & \textbf{Runs} & \textbf{Score (\%)} & \textbf{Checkpoints} & \textbf{Termination modes} \\
\midrule
reactive            & 4 & 10 & 1/5 & time\_limit $\times4$ (0 collisions) \\
bc (MLP)            & 4 & 10 & 1/5 & contact $\times4$ \\
Inkling-2 & 4 & 10 & 1/5 & contact $\times3$, invalid\_action $\times1$ \\
MiniMax-M2.7$^\dagger$ & 3 & 10 & 1/5 & contact $\times3$ \\
planner             & 4 & 40 & 3/5 & time\_limit $\times3$, contact $\times1$ \\
\bottomrule
\end{tabular}
\end{table}

\paragraph{Vision-language pilot.} On the same bridge layout with RGB+depth enabled, the native
vision-language model Nemotron-3.5-Super-VL (full budgets: 100 turns, 1800\,s) grounded
the scene correctly (it identified the barrier from RGB, cross-checked its extent against depth,
and committed to a right-side detour), then misjudged the near-edge clearance and contacted the
barrier corner at $t=7.25$\,s (position $\approx(6.25, 0.93, 1.38)$\,m; 1/5 checkpoints, 10\% score;
53 turns, 509\,s wall). Perception and intent were correct; geometric clearance reasoning was
not. The other endpoints tested (GLM-5.3-Flash, MiniMax-M2.7) reject image parts at
the provider (HTTP 400), so the MiniMax-M2.7 arm is text-observation only; vision capability and
model identity are confounded in this pilot and are separated in the frozen protocol's sensor tracks.

\paragraph{Failure modes.} Three distinct non-planner failure modes appear. (i)~Contact at
the detour edge (BC, both LLMs, vision model): the policy commits to a lateral route without
sufficient clearance margin. (ii)~Schema violation: Inkling-2 issued a 25-tick hold against the
documented 1--10 limit, terminating the episode as \code{invalid\_action}; instruction-following on
the action contract is itself part of piloting competence, and the environment was not relaxed.
(iii)~Infrastructure: MiniMax-M2.7 intermittently ended its first turn as text-only with zero tool
calls (the agent process exited cleanly with no episode opened); 2 of 4 pilot runs failed this way,
one reproducibly after the protocol-limited retry. Such runs are recorded as infrastructure failures
with null metrics, never imputed as policy scores.

\paragraph{Learned-policy design notes (negative results).} The first BC fit imitated all four
command components including yaw and collapsed in closed loop (contact at 4--18\,s on every world)
despite low validation MSE: the planner's sensing-scan yaw is not identifiable from the current
observation, and the imitated yaw bias rotated the depth cone off the travel direction. The primary
BC comparator therefore imitates translational velocity only (3 outputs) and shares the planner's
target-bearing yaw rule at serve time. One DAgger iteration (40 BC-executed, planner-labelled
rollouts) improved validation MSE ($0.0279\to0.0135$) but \emph{worsened} closed-loop behavior
(0/5 checkpoints, contact ${\sim}27$\,s), indicating the bottleneck is missing episode memory rather
than covariate shift. BC tuning was stopped after these two iterations; no baseline was tuned toward
a desired score.

\subsection{Synthesis}
\label{subsec:synthesis}

\paragraph{Measured strengths of language models (RQ3).} The evidence separates semantic competence
from metric control. Inkling-2 decomposes multi-stage missions reliably in the commander
micro-experiment (structural score $0.919$; \S\ref{subsec:commander}) while the same model fails
closed-loop piloting; the vision-language pilot grounds the scene correctly (identifying the
barrier from RGB, cross-checking its extent against depth, and committing to a correct detour
intent) before failing on clearance geometry; and Inkling-2 passes the recovery-stage checkpoint
in $6/8$ encountered episodes by avoiding the dead end entirely (\S\ref{subsec:results}). Mission
semantics, scene grounding, intent selection and qualitative route reasoning are therefore
strengths that a pilot architecture can exploit at the slow decision layers.

\paragraph{What the interface contract can teach (RQ4).} Instruction corrects declaration and format
failures: the documented action contract (velocity bounds, hold durations, yaw range) and the
strict observe--decide--step loop are prompt-level interventions, and mission structure and
observation-encoding usage are likewise instructable. The effect is partial and measurable:
action-contract violations (\code{invalid\_action}) persist and rise on harder held-out layouts
and under sensor OOD (\S\ref{subsec:results}), so instruction reduces but does not eliminate
contract errors. Within-episode history is usable through the context window, but a persistent
metric map is not reliably maintained by instruction alone. The teachable layer is therefore the
\emph{contract and the mission structure}, not the metric geometry. Which failures resist
instruction, why they arise, and what research should do about them is taken up in
\S\ref{sec:discussion}.

\subsection{Layer-wise capability assessment}
\label{subsec:verdict}

Table~\ref{tab:verdict} consolidates the measured evidence into a layer-wise capability
assessment. The evaluated language models are competent
\emph{mission-level reasoners}: decomposition into ordered legal subgoals is reliable
(structural score $0.919$, with the $n=4$ caveat of \S\ref{subsec:commander}), scene grounding
and intent selection are repeatedly correct, and dead-end avoidance is partially reliable
($6/8$ encountered episodes). They are \emph{not yet pilots}: across 46 scored frozen LLM runs
(nominal and sensor-OOD, both model arms) there are zero collision-free mission completions,
best progress is $9.3\%$ against the mapping planner's $70.6\%$, and the boundary is precise
and replicating: the first clearance-critical detour, where strict completion is $0/11$ and
$0/6$ against the planner's $90\%$. Active sensing fails outright, instrumented recovery is
unobserved, and contract discipline degrades under sensor OOD. The low-level layer must remain
controller-owned: the shared contract excludes raw motor and attitude control from every model,
and the measurements support that exclusion: model setpoints are trackable in straight flight
but unsafe at clearance margins (contact penetration, negative minimum clearance), while the
classical inner loop passes $60/60$ verification sweeps. A larger model does not move this
boundary (\S\ref{subsec:results}), and inference latency already dominates mission budgets
under the paused clock ($141$--$358$\,s wall per scored LLM run vs.\ $18$--$42$\,s for
classical and BC pilots).

The architecture these measurements support is a language model at the slow semantic layers
(commander, advisory) above a fast classical or memory-equipped learned inner loop; the
double dissociation (the same model commands well and pilots badly) is the evidence that the
two roles should be separated rather than merged. This assessment is scoped to the tested models
under one frozen protocol with a paused clock, five seeds per world, and a behavior-cloned
rather than RL-tuned learned comparator; it is not a universal claim about language models as
pilots, and the frontier extension arm (\S\ref{subsec:extension}) finds that hosted frontier
models do not move the boundary under the strict-loop interface: all 18 extension episodes
score $0\%$, budget-bound before the first detour.

\begin{table}[t]
\centering\small
\caption{Layer-wise capability assessment for the evaluated language models, with the deciding evidence.
``Controller-owned'' means the layer is excluded from the model contract by design and verified
separately. Denominators: encountered episodes for detour/sensing/avoidance, eligible for strict
recovery; structural commander scores are a four-mission development probe.}
\label{tab:verdict}
\begin{tabular}{@{}p{0.24\linewidth}p{0.20\linewidth}p{0.48\linewidth}@{}}
\toprule
\textbf{Layer / aspect} & \textbf{Assessment} & \textbf{Deciding evidence} \\
\midrule
Mission decomposition (commander) & Reliable (structural) & $0.919$ / $0.823$ mean structural score; ordered inspection perfect (Table~\ref{tab:commander}) \\
Scene grounding \& intent & Correct perception, failed geometry & Vision pilot: correct barrier identification and detour intent, contact at $t=7.25$\,s on clearance \\
Dead-end avoidance / recovery-stage progress & Partial & $6/8$ encountered, all by avoidance; strict instrumented recovery $0$ (eligible $n=1$) \\
Clearance-critical detour & Fails & $0/11$ and $0/6$ strict completions vs.\ planner $90\%$ ($20$ encountered) \\
Active sensing (visible-before-commit) & Fails & $0$ for every non-planner policy vs.\ planner $71.3\%$ ($n=14$) \\
Closed-loop piloting (shaped velocity) & Not yet & $0$ successes in $46$ scored LLM runs; best progress $9.3\%$ vs.\ planner $70.6\%$, $50\%$ success \\
Action-contract compliance & Teachable, degrades under OOD & $12/26$ \code{invalid\_action} ($9/20$ nominal, $3/6$ OOD) \\
Low-level stabilization / attitude / motor & Controller-owned & Contract excludes it; setpoints trackable straight, unsafe at margins; inner loop $60/60$ \\
\bottomrule
\end{tabular}
\end{table}

\subsection{Framework verification}
\label{subsec:verify}

The substrate and harness are verified on the development machine (Table~\ref{tab:verify}). These are bounded verification episodes and
unit tests that validate the framework; they are not benchmark rankings. Two
controller findings shaped the shared interface: an instantaneous far/diagonal waypoint setpoint
makes the geometric controller demand large lateral acceleration and flip the drone, so the
classical baseline ramps the position setpoint at a bounded speed (a rate-limited planner); and a
pure yaw rotation beyond $120^\circ$ was initially misclassified as a flip, fixed by testing body-up
alignment (invariant to yaw) rather than a quaternion component. A compact lossless observation
encoding was measured to reduce a full observation from $74{,}857$ to $6{,}382$ characters
($0.085\times$), and multi-process parallelism was measured \emph{slower} ($0.83\times$) than a warm
sequential process on the development machine, motivating the sequential default.

\begin{table}[t]
\centering\small
\caption{Framework verification (bounded verification episodes / unit tests; not the benchmark).}
\label{tab:verify}
\begin{tabular}{@{}p{0.46\linewidth}p{0.46\linewidth}@{}}
\toprule
\textbf{Check} & \textbf{Result} \\
\midrule
Mellinger hover (final error) & $0.059$\,m, no crash \\
Classical task sweep & $10/10$ succeed \\
Conventional (Mellinger+PID) $\times\,3$ clocks $\times\,10$ tasks & $60/60$ succeed \\
Sensor verification (proprio / camera / depth) & $10/10$ checks pass \\
Raycast depth vs.\ analytic geometry & center $1.114$\,m vs.\ true $1.145$\,m \\
Autonomous navigation, 3 worlds (easy) & $3/3$ succeed, $0$ collisions \\
Difficulty sweep (seed 0) & $5/12$ succeed; distinct collision/clearance/timeout modes \\
Unit suite (v2, post shaped-\vel{} fix) & $91$ tests pass \\
Shaped-\vel{} replay of legacy flip case & completes; $17^\circ$ peak tilt vs.\ $120^\circ$ legacy \\
Compact observation encoding & $74{,}857 \to 6{,}382$ chars ($0.085\times$) \\
Multi-process vs.\ warm sequential & $0.83\times$ (parallel slower) \\
\bottomrule
\end{tabular}
\end{table}
\section{Causes, Research Directions, and Limitations}
\label{sec:discussion}

This section answers RQ5: why the instruction-resistant failures arise, and how research should
move to address them. It also states the limitations that bound every answer in this paper. The
measured strengths and the teachable layer are established in \S\ref{subsec:synthesis}; what
follows converts the resistant failures into a research agenda.

\paragraph{What resists instruction, and why (RQ4--RQ5).} Three failures resist prompt-level correction in
the measured runs. (i) \emph{Clearance geometry}: correct perception and intent still end in
contact when the model must reason about metric margins from a tokenized depth array; the vision
pilot's corner contact and the universal first-detour failure are instances. (ii) \emph{Latency
compensation}: every frozen score is a paused-clock ceiling; a model that thinks for seconds
cannot close a millisecond loop, and no prompt removes inference latency. (iii) \emph{Persistent
memory}: the DAgger negative result locates the learned comparator's bottleneck in missing
episode memory rather than covariate shift (\S\ref{sec:prelim}), and LLM pilots show no reliable
persistent metric map across a long episode. These are substrate limitations: numeric arrays are
a poor medium for metric spatial reasoning, autoregressive decoding imposes latency, and
context-bounded history is not a metric map, so they point to training and architecture rather
than instruction: spatially grounded representations or depth-to-occupancy front-ends,
controller-side clearance verification, external persistent memory, and the real-time clock sweep. The frontier
extension arm (\S\ref{subsec:extension}) finds that scale alone does not move this boundary:
three hosted frontier models score $0\%$ in all 18 episodes, throughput-bound before the first
detour under the strict-loop interface. The
frozen evidence locates the boundary in adaptive navigation, not low-level stabilization, and
safety validation precedes any hardware transfer.

\paragraph{Two barriers, and why aggregate success cannot separate them.} The frozen matrix and
the frontier extension fail at different places, and conflating them would misread both. The
frozen pilots reach the first clearance-critical detour and fail there: a capability boundary. The
frontier extension never reaches it: at $5$--$13$\,s per generation under a strict
one-call-per-generation interface, a full mission budget purchases $2$--$3$\,s of simulated flight,
and the traces show correct piloting (stable velocities, zero collisions) until the budget ends: a
throughput boundary. Trace-level turn accounting, decomposing counted turns into thinking-only,
text-only and tool-use events, is what separates the two, and it is a methodological requirement
for agentic robot evaluation generally: a benchmark that reports only aggregate success, without
accounting for what a turn buys, cannot tell an interface limit from a capability limit. Model
scale moves neither barrier in our measurements.

\paragraph{Simulation fidelity.} MuJoCo is not photoreal; the visual sim-to-real gap to a real
Crazyflie camera is large. We mitigate with textured scenes, visual domain randomization and matched
intrinsics, and report a transfer gap rather than claiming photographic fidelity. Localization is
oracle in simulation, not a realistic visual-inertial estimator; we do not claim a deployed VIO
system. Ground effect, downwash and inter-drone aerodynamics are not modeled in this work.
The sim-to-real claim is bounded: a sim-to-real-ready interface, a validated subset, and a
measured transfer gap, not a claim that every task transfers. In the simulation itself, the LLM
pilots issued unsafe control proposals: out-of-contract hold durations, out-of-range yaw commands,
and clearance-violating setpoints that ended in contact. For safety reasons we therefore did not
perform sim-to-real transfer experiments with these policies; hardware transfer is deferred until
independent safety validation exists. Research on language models as robot control policies is at a
very early stage, and these failure modes are part of why physical deployment is premature.

\paragraph{Limitations.} Three bounds shape every claim in this paper. First, the prior literature is
thin: only a handful of works evaluate generalist language models as closed-loop UAV pilots, so there
are few established protocols or reference results to compare against, and the frozen protocol here
is a proposal for the community rather than a settled standard. Second, inference latency is a
property of the substrate, not of the prompt: hosted models generate in seconds, which caps the
control rate they can sustain, and provider rate limits and incomplete cost reporting make the
latency--cost axis only partially observable. Third, language models are black boxes: we observe
commands, tokens and traces, not internal representations, so behavioral evidence characterizes
what a model does but cannot certify why, nor guarantee its behavior outside the evaluated
distribution. Extended per-design control statements and the ethics and safety statement are in
Appendices~\ref{app:controls}--\ref{app:ethics}.

\paragraph{Reproducibility.} The simulator, classical baselines and learned comparator run on
commodity hardware; the protocol is versioned by freeze hashes; raw prompts, outputs and traces
are logged (provider-default sampling; per-run temperature is not recorded); and v1/v2 results are
never merged. The frozen evaluation, BC training and LLM sweeps are complete under the freeze
manifest (\S\ref{subsec:results}). Code, frozen manifests, prompts and run traces are available at
\url{https://dineshresearch.github.io/aerolab/}.

\subsection{Next steps}
\label{subsec:nextsteps}

The frozen measurements close one protocol version, not the research program. Three extensions
follow directly from the two-barrier separation. Each is pre-declarable as a new manifest arm
(\code{run\_kind=extension}) under unchanged protocol and source hashes, so no result reported in
this paper is revised by them; comparisons remain per-layout on identical layouts and seeds.

\paragraph{Throughput-matched decision models.} The extension's turn accounting identifies
generation latency and tokens per useful action, not model scale, as the binding constraint at the
pilot interface: ${\sim}4$ generations per $0.1$\,s of simulated flight at $5$--$13$\,s per
generation. The next arm therefore sweeps decision models optimized for latency and token cost per
command rather than for aggregate benchmark intelligence: distilled and quantized sub-10B
open-weight small language models, whose agentic competence per token and per joule is increasingly
competitive with frontier hosts~\citep{slmagents}, served both on host GPUs and on edge accelerators
aboard the airframe. Two levers make the sweep informative. On the inference side, speculative
decoding~\citep{leviathan2023} and streaming or chunked execution~\citep{rtc,reflex,aac2026} amortize
one generation over several control ticks; because \aerolab{}'s inner loop and clearance checks
remain controller-side, chunking changes the decision cadence, never the safety envelope. On the
interface side, the compact lossless observation encoding already in the harness gains a
token-budget axis (observation and action tokens per decision), reported alongside wall-s/turn and
sim-s/turn so throughput is a measured per-model quantity rather than a provider property. The
hypothesis is two-sided and pre-declared: throughput-matched models should convert mission budget
into simulated flight and reach the first detour, exposing whether the capability barrier then
appears at the same clearance-critical event; if small models stall earlier than frontier hosts at
equal simulated flight, the boundary is capability rather than throughput. Onboard token rates are
measured, not assumed, and the arm reports which decision layers (commander versus pilot) fit
onboard and which must remain offboard.

\paragraph{Frontier hosts beyond the freeze.} GPT-6 Astra~\citep{gpt6astra} and Claude Fable
5.2~\citep{claudefable52,fable52release} were released after the freeze manifest and after the
extension arms (DeepSeek-V4-Pro, Qwen4-Max, Kimi-K3.1-Pro); they form the next pre-declared extension
arms on identical layouts and seeds, under the same strict-loop interface, turn accounting and
credit metering. Their relevance is mechanism, not rank: longer effective context and stronger
spatial reasoning test whether the clearance-geometry and persistent-memory failures are
substrate-bound or scale-bound, and falling list prices (Fable 5.2 at $20\%$ below the 5.1
generation) make cost per completed mission, not cost per token, the reporting unit. Each frontier
arm is paired with an interface variant (chunked command horizon; separated commander and pilot
roles) as a distinct manifest, so a capability gain is never confounded with a throughput gain ---
the conflation the turn accounting in \S\ref{subsec:extension} was built to prevent. Scale moved
neither barrier in the measured arms; these arms test whether that statement survives the next
model generation, and the frozen matrix remains untouched either way.

\paragraph{Sim-to-real transfer, staged and safety-gated.} The bounded sim-to-real claim becomes a
measurable program in five stages. (i)~Airframe system identification of the \code{cf2x\_T350}
model against the real Crazyflie-class airframe (thrust map, drag, actuator latency, IMU noise),
with dynamics randomization over the identified residuals~\citep{peng2018} and visual randomization
over textures and lighting~\citep{tobin2017}. (ii)~A transfer tier that replaces oracle localization
with a visual-inertial estimator~\citep{vinsmono}, retaining motion capture only as evaluator ground
truth. (iii)~An independent controller-side safety envelope --- clearance verification, rate and
geofence limits, and a kill switch --- that no policy can bypass, directly motivated by the unsafe
proposals measured in simulation. (iv)~A slow/safe hardware subset (straight corridor transit,
single gate pass) whose gate geometry already carries real-flight evidence in the \crazyflow{}
lineage~\citep{lsyracing,crazyflow}. (v)~A paired transfer-gap metric (sim/real success, clearance
margin, trajectory deviation) reported as a gap, never as fidelity. Hardware runs remain gated on
independent safety validation (Appendix~\ref{app:ethics}); the present pilots' contact-ending
proposals disqualify them from hardware until both the envelope and a passing policy exist. This
staging converts the paper's sim-to-real limitation into a schedule of falsifiable measurements
without weakening the claim made here.
\section{Conclusion}
\label{sec:conclusion}

This paper asked whether generalist language models can pilot UAVs and answered with a frozen,
hash-locked evaluation across the model capability spectrum, a frontier extension, and a released
framework. Two findings define the answer. First, a \emph{capability boundary}: no language model
completes any mission under the locked 130-run protocol, while a persistent-map planner completes
half the held-out missions; the boundary lies at clearance-critical adaptive navigation, not
low-level stabilization. Second, a \emph{two-barrier separation}: frontier-scale models score $0\%$
in all 18 extension episodes, yet trace-level turn accounting shows they are throughput-bound
before reaching the first detour, not capability-bound at it; model scale moves neither barrier.
Table~\ref{tab:verdict} (\S\ref{subsec:verdict}) consolidates the layer-wise assessment: high-level
mission reasoning is usable, closed-loop piloting is not yet, and low-level control must remain
controller-owned.

\emph{RQ1: can they close the loop?} Not yet. A persistent-map planner completes half the held-out
missions ($70.6\%$ weighted progress) while LLM pilots stay below $10\%$ and fail at the first
detour ($0/17$ strict completions). Every score is a paused-clock ceiling, so real-time flight is
strictly harder. The boundary lies in adaptive navigation (route choice, memory, recovery, active
sensing), not in low-level stabilization, which the shared controller handles for every policy.

\emph{RQ2: which model comes closest?} Inkling-2 significantly outperforms MiniMax-M2.7, passes
the recovery-stage checkpoint in $6/8$ encountered episodes (in every case by avoiding the dead
end rather than recovering from it), and never exhibits the hosted-agent infrastructure failures
that cut into the MiniMax-M2.7 arm. Contract compliance and infrastructure reliability are
failure axes unique to the agentic setting, alongside capability itself. A predeclared frontier
extension arm evaluates three hosted frontier models on the same frozen layouts under separate
manifests (18 episodes): none moves the boundary; all score $0\%$, throughput-bound before the
first detour under the strict-loop interface (\S\ref{subsec:extension}).

\emph{RQ3: what are they good at?} Mission decomposition (commander structural score $0.919$),
scene grounding, and intent selection are measured strengths: the same model that fails
closed-loop piloting decomposes multi-stage missions reliably, and the vision pilot perceives and
intends correctly before failing on clearance geometry. These competences belong at the slow
decision layers of a pilot architecture.

\emph{RQ4: what can be taught?} The action contract and mission structure are teachable by
instruction, partially and measurably: contract violations persist and rise on harder layouts and
under sensor OOD. Clearance geometry, latency compensation and persistent metric memory resist
instruction.

\emph{RQ5: why, and where next?} The resistant failures trace to substrate properties (tokenized
numeric observations are a poor medium for metric spatial reasoning, autoregressive decoding
imposes latency, and context-bounded history is not a metric map) and motivate spatially grounded
representations or depth-to-occupancy front-ends, controller-side clearance verification,
external persistent memory, and the real-time clock sweep.

The framework built to obtain these answers, \aerolab{}, is a benchmark layer on an existing
JAX-native MuJoCo drone simulator with a control decomposition, a shared shaped velocity interface, a latency-aware clock
protocol, capability-oriented worlds with disjoint splits and a sensor-OOD axis, and a
harness-agnostic multi-harness evaluation layer. It is released so that the community can re-run the
frozen protocol and evaluate future models. Because the evaluated pilots
issued unsafe control proposals in simulation, no sim-to-real transfer experiments were performed;
language-model-based robot control remains at a very early research stage. Future work is specified
as pre-declarable extension arms in \S\ref{subsec:nextsteps}: throughput-matched decision models,
post-freeze frontier hosts (GPT-6 Astra, Claude Fable 5.2), and a safety-gated sim-to-real program
with a paired transfer-gap metric; a larger seed budget, a GPU-trained RL specialist, a
photoreal-splat tier and an optional VLM track remain queued under the same manifest discipline.

\bibliographystyle{plainnat}
\bibliography{refs}

\appendix
\section{Frozen prompt and action contract}
\label{app:prompt}

The model-facing prompt is a frozen artifact (SHA-256 \code{e4a2b617\ldots}); it is reproduced
verbatim below, with line breaks inserted for typesetting and no wording changed. It is identical
for every LLM run in the pilot and the frozen matrix.

{\footnotesize
\begin{verbatim}
You control one assigned simulated drone episode. This is adaptive navigation using world-frame
velocity commands above a conventional flight controller, not low-level motor control. Use only
the aerolab world tools and your own within-episode observation history. Do not read files, source
code, evaluator geometry, other sessions, web pages or other MCP servers.

Call world_reset once to open the assigned episode; reset never restarts it. Repeatedly call
world_observe, compute a command, then world_step until done. Commands are [vx, vy, vz, absolute
world yaw radians], componentwise velocity bounds +/-1.2 m/s and yaw in [-pi,pi]. Each command
holds 1..10 ticks at 100 Hz. Paused simulation advances only through world_step. Do not assume
unlimited tool calls, turns or wall time.

Controller contract (identical for classical, behavior-cloned and LLM pilots): velocity references
are smoothed at 100 Hz with horizontal acceleration <=3.0 m/s^2, vertical acceleration <=2.0 m/s^2,
per-axis jerk limit 20.0 m/s^3 and a 0.15 s approach time constant. The desired thrust-vector tilt
is capped at 30 degrees; actual attitude and velocity can still overshoot because of motor/attitude
dynamics. Airborne spawn starts in calibrated hover, and a zero velocity command holds a leashed
position reference. This is not obstacle avoidance or a safety guarantee. Ramp commands, monitor
measured velocity/tilt, brake early and avoid abrupt sign reversals while tilted. Keep tilt low
near obstacles; do not expect a command to instantly change velocity. These controller facts are
not route hints.

Proprioception contains position, world velocity, quaternion xyzw, and angular velocity. Depth is a
calibrated 24x32 (HxW) forward ray-distance image at 10 Hz, row-major, with a range limit
(max_range), capture time, and captured camera position/rotation. The wire encoding is compact and
lossless: a null depth pixel is invalid/dropout (unknown, not free space); a pixel equal to
max_range means no hit within range. The validity and hit masks follow from these rules and are not
sent separately. Local camera rays are static calibration, recomputable from camera.resolution_wh
and camera.fov_y_degrees using the formula in camera.depth_encoding; rotate them by the captured
camera_rotation (not the current pose) and add camera_position to back-project depth into world
points. Oracle localization is shared by all policies. Images are unavailable in the primary depth
track.

The structured mission gives the current ordered checkpoint, its radius, and legal bounds. Earlier
checkpoints keep their credit, but revisiting them earns no new credit. Follow checkpoint order;
temporary retreat and turning to inspect are allowed. Preserve your map/history within this episode
and update it from observations. Your strategy and intermediate routes must derive from permitted
data, not hidden route hints. You may use the execute JavaScript sandbox to generate and run
feedback controllers and batch world-tool calls, checking done after each action. This is the
generated-controller agent-plus-harness track, not one LLM inference per control tick. Do not
install, import or invoke filesystem, shell or network helpers.

A collision terminates the episode. Failures are legitimate data: never restart, alter the scene,
or invent a score. Evaluator metrics are unavailable until termination; call world_score only when
done. End with a brief factual summary.
\end{verbatim}
}

\paragraph{Numeric contract (frozen protocol \code{configs/benchmark\_v2.json}).}
Velocity limit $\pm 1.2$\,m/s per component; absolute world yaw in $[-\pi,\pi]$\,rad; hold
$1$--$10$ ticks at $100$\,Hz; shaped front end: horizontal accel $\le 3.0$\,m/s$^2$, vertical
$\le 2.0$\,m/s$^2$, jerk $\le 20$\,m/s$^3$, approach time constant $0.15$\,s, tilt cap
$30^\circ$, position leash $0.15$\,m (xy) / $0.1$\,m (z), calibrated hover spawn. Budgets:
$100$ LLM turns, $12{,}000$ tool calls, $1800$\,s wall per episode, at most one infrastructure
retry. Scoring: pre-contact weighted checkpoint progress (zone weights $1/2/3$), first-contact
terminal semantics with $10^{-6}$\,m tolerance, $5$\,cm margin compliance, no dense route credit.
Sensor-OOD condition adds depth noise $0.03$\,m, $+0.1$\,s latency and $10\%$ dropout to the
nominal track. Realized termination modes: \code{contact}, \code{invalid\_action},
\code{time\_limit} (step/wall/tool budget exhaustion is reported here), \code{mission\_complete},
\code{agent\_stopped} (the agent ended the episode without completion); infrastructure failures are
recorded separately with null metrics.

\section{Full per-layout matrix}
\label{app:board}

Table~\ref{tab:fullboard} is the complete frozen matrix behind Figure~\ref{fig:board}: every
scheduled layout $\times$ policy, with weighted progress and termination glyph. It is computed
directly from the 130 frozen run records; no replay or re-simulation is involved.

\begin{table}[h]
\centering\scriptsize
\caption{Full frozen matrix. Cells: weighted progress (\%) and termination glyph
(S mission\_complete, C contact, I invalid\_action, T time\_limit, ? agent\_stopped); X = infrastructure
failure (excluded, never imputed). F/H = familiar / held-out composition; (OOD) = sensor-OOD
condition. Column keys: \code{llm\_small} = Inkling-2, \code{llm\_large} = MiniMax-M2.7.
The MiniMax-M2.7 arm is scored on 20/26 layouts.}
\label{tab:fullboard}
\begin{tabular}{@{}llccccc@{}}
\toprule
\textbf{Layout} & \textbf{Str.} & \textbf{reactive} & \textbf{planner} & \textbf{bc} & \textbf{llm\_small} & \textbf{llm\_large} \\
\midrule
bridge 1000 & F & 10.0 T & 40.0 C & 10.0 C & 10.0 C & 0.0 C \\
bridge 1001 & F & 0.0 T & 100.0 S & 0.0 C & 0.0 C & 0.0 C \\
bridge 1002 & H & 0.0 C & 100.0 S & 0.0 C & 8.3 C & 0.0 C \\
bridge 1003 & H & 10.0 T & 100.0 S & 10.0 C & 10.0 C & 10.0 C \\
bridge 1004 & H & 0.0 C & 45.5 T & 0.0 C & 0.0 I & 0.0 C \\
factory 1000 & F & 10.0 T & 40.0 C & 10.0 C & 10.0 C & 10.0 C \\
factory 1001 & F & 0.0 T & 100.0 S & 0.0 C & 0.0 C & 0.0 C \\
factory 1002 & H & 0.0 C & 100.0 S & 0.0 C & 8.3 I & 0.0 C \\
factory 1003 & H & 10.0 T & 100.0 S & 10.0 C & 10.0 C & 10.0 C \\
factory 1004 & H & 0.0 C & 45.5 T & 0.0 C & 27.3 C & X \\
disaster 1000 & F & 10.0 T & 40.0 T & 10.0 C & 10.0 C & 10.0 C \\
disaster 1001 & F & 0.0 T & 100.0 S & 0.0 C & 0.0 I & 0.0 C \\
disaster 1002 & H & 0.0 C & 50.0 C & 0.0 C & 8.3 I & X \\
disaster 1003 & H & 10.0 T & 20.0 C & 10.0 C & 10.0 I & X \\
disaster 1004 & H & 0.0 C & 45.5 T & 0.0 C & 27.3 I & X \\
powerline 1000 & F & 10.0 T & 40.0 T & 10.0 C & 10.0 C & 10.0 C \\
powerline 1001 & F & 0.0 T & 100.0 S & 0.0 C & 0.0 I & 0.0 C \\
powerline 1002 & H & 0.0 C & 100.0 S & 0.0 C & 0.0 C & 0.0 C \\
powerline 1003 & H & 10.0 T & 100.0 S & 10.0 C & 10.0 I & 10.0 C \\
powerline 1004 & H & 0.0 C & 45.5 T & 0.0 C & 27.3 I & 0.0 C \\
\addlinespace
factory 1000 (OOD) & F & 10.0 C & 40.0 T & 0.0 C & 10.0 C & 10.0 C \\
factory 1001 (OOD) & F & 0.0 C & 100.0 S & 0.0 C & 0.0 C & X \\
factory 1002 (OOD) & H & 0.0 C & 100.0 S & 0.0 C & 0.0 I & 0.0 C \\
disaster 1000 (OOD) & F & 10.0 C & 40.0 T & 0.0 C & 10.0 I & 0.0 ? \\
disaster 1001 (OOD) & F & 0.0 C & 100.0 S & 0.0 C & 0.0 I & 0.0 C \\
disaster 1002 (OOD) & H & 0.0 C & 100.0 S & 0.0 C & 0.0 C & X \\
\bottomrule
\end{tabular}

\end{table}

\section{What each design does not control}
\label{app:controls}

\paragraph{Commander micro-experiment.} Four missions, one attempt per model, heuristic structural
scoring (two checks are known keyword false-positives), and cold-start generation latency. It
measures interface feasibility, not mission execution, and cannot rank commanders reliably; the
infeasible-mission score conflates refusal with decomposition failure.

\paragraph{Development pilot.} One layout per world: bootstrap intervals are degenerate and no
ranking uncertainty is claimed. The vision pilot confounds model identity with vision capability
(the MiniMax-M2.7 endpoint rejects image parts); the frozen sensor tracks separate them.

\paragraph{Frozen matrix.} Five seeds per world; binary-outcome intervals can degenerate.
Composition is not isolated from realized geometric difficulty (the planner's OOD rise is a
difficulty artifact, not robustness evidence). One model per arm cannot separate model-family
effects from other model properties. The paused clock makes every score a zero-latency ceiling; the real-time and
hover-while-thinking sweeps are specified but not run under this freeze. The MiniMax-M2.7 provider reports
no cost field, so the cost axis is partially measured.

\paragraph{Sensor-OOD axis.} Noise, latency and dropout co-vary with a fixed set of OOD layouts;
sensor degradation is therefore not separated from layout geometry, and paired OOD differences
inherit the composition confound.

\paragraph{Evidence provenance.} Figure~\ref{fig:board} and Table~\ref{tab:fullboard} are computed
from the frozen records only. Quoted self-reports in \S\ref{subsec:results} are verbatim final
assistant messages from the logged harness sessions (\code{attempts/*/stdout.jsonl}); they are the
model's stated diagnoses, not evidence of internal reasoning, and mid-episode reasoning is not
logged as text (the agent acts through tool calls and an optional JavaScript sandbox).

\section{Limitations}
\label{app:limitations}

\paragraph{The frozen matrix is a paused-clock ceiling.} Simulation advances only through commanded
steps, so inference latency never perturbs flight in the reported numbers. The latency-aware clock
protocol is a design contribution with framework verification (three clocks $\times$ ten tasks),
not a measured latency sweep; real-time rankings may differ and are deferred to future work.

\paragraph{The capability analysis rests on two models.} Five models are evaluated in total, but
the frozen capability analysis rests on two open-weight models, Inkling-2 (750B parameters) and
MiniMax-M2.7, and cannot establish a capability threshold for LLMs as a class; the three
frontier-extension models are throughput-bound under the strict-loop interface and contribute no
capability evidence at the detour. The Inkling-2-over-MiniMax-M2.7 ordering is a
measurement under one harness, prompt and budget, not a scaling law.

\paragraph{Small samples and degenerate intervals.} Five seeds per world and five layouts per
stratum leave capability subgroups small (detour denominators 6--20); percentile intervals on
binary outcomes degenerate, and the held-out reversal for Inkling-2 is exploratory.

\paragraph{Infrastructure exclusions are informative, not neutral.} The MiniMax-M2.7 arm's 6/26 exclusions
(3 reproducible text-only first turns, 3 provider rate-limits) are themselves a reliability
finding, but they also shrink its scored denominator to 20/26 (disaster-nominal $n=2$); comparisons
involving that arm carry the missingness explicitly.

\paragraph{The action and observation spaces define a measurement boundary.} The shaped \vel{}
menu, oracle localization and 24$\times$32 depth image are the interface; a model may fail because
the interface cannot express the needed behavior (e.g.\ clearance reasoning from a narrow forward
FOV), not because of ``intelligence''. Scores cannot separate interface limits from model limits.

\paragraph{The learned comparator is information-mismatched.} A memoryless MLP imitating a stateful
planner cannot reproduce history-dependent choices; the BC negative result bounds this comparator,
not learned adaptive navigation generally. A tuned RL specialist is outside the scope of this work.

\paragraph{Simulation fidelity and deployment.} MuJoCo is not photoreal; oracle localization is not
a deployed estimator; ground effect and downwash are unmodeled. The evaluated LLM pilots issued
unsafe control proposals in simulation, so no sim-to-real transfer experiments were performed.
Nothing here certifies an LLM pilot
for real flight (Appendix~\ref{app:ethics}).

\section{Ethics and safety statement}
\label{app:ethics}

All evaluation is simulation-only; no human subjects, personal data, or real aircraft are involved.
All reported results are computed from the frozen run records; failures (contacts, schema
violations, infrastructure exclusions) are disclosed as measured, and no result is imputed or
best-of-N selected. Hosted models are used under
their providers' terms; the MiniMax-M2.7 sweep ran under explicit budget authorization, and its spend is
reported as unquantified where the provider exposes no cost field. The evaluated agents
issued unsafe or contract-violating commands in simulation: out-of-contract hold durations,
out-of-range yaw commands, and clearance-violating setpoints ending in contact. For safety reasons
we did not perform sim-to-real transfer experiments, and we state that these models are
not certified pilots: research on language models as robot control policies is at a very early
stage, and any future hardware transfer requires independent safety checks, deterministic
envelopes and stopping mechanisms that do not rely on the model's judgment alone. The benchmark's
safety contribution is measuring these failure modes, not demonstrating safe autonomy.

\section{Freeze provenance and reproduction}
\label{app:freeze}

The frozen evaluation is identified by the following hashes
(\code{results/v2/freeze\_manifest.json}), locking source, prompt, BC checkpoint and all 68 layout
hashes before any test run:

{\footnotesize
\begin{verbatim}
protocol 3a10ac5b63e5cd1db86835529c524363452c4c5600159b6fa593bb6fb971cf1c
digest   96fcce6f9dd53f7d54bf883e063efba2b8163cae81d72ba02f33e2e8dbf190ed
\end{verbatim}
}

\noindent Frozen artifacts:
\begin{itemize}
\item prompt \code{configs/navigation\_prompt.txt}, SHA-256 \code{e4a2b617\ldots};
\item BC checkpoint \code{results/v2/bc\_policy\_frozen\_vel.npz}, SHA-256 \code{01c2e228\ldots}.
\end{itemize}
Only infrastructure failures qualify for the single bounded retry; provider errors are never
retried, and policy failures are preserved. Reproduction:
\begin{itemize}
\item \code{run\_llm\_sweep.py} (in \code{scripts/}) with the frozen protocol and manifest
arguments regenerates the LLM arms; classical arms run through the same
\code{NavigationEpisode} scorer.
\item \code{compare\_models.py} (in \code{scripts/}) with the frozen protocol and the stage4
directories as inputs regenerates the aggregation, the paired differences and the bootstrap
intervals; it writes \code{model\_comparison/} under \code{results/v2/}.
\end{itemize}
Raw traces, tool calls and self-reports are archived per attempt under
\code{results/v2/stage4\_* /attempts/}. v1 and v2 results are never merged; new experimental arms
must be labeled under new manifests (v2.1/development tracks), not folded into this freeze.

\section{Reusing the framework}
\label{app:reuse}

\aerolab{} is released so that the questions of \S\ref{sec:questions} can be re-evaluated for
future models on identical worlds and under an identical protocol. The reuse workflow is:

\begin{enumerate}
\item \textbf{Install and verify.} The simulator, classical baselines and learned comparator run
on a commodity CPU-only machine. The unit suite (91 protocol/environment tests and 22 harness
tests) and the bounded verification episodes (\S\ref{subsec:verify}) establish that the substrate,
sensors, controllers and scoring behave as specified before any model is evaluated.
\item \textbf{Reproduce the frozen evaluation.} \code{run\_llm\_sweep.py} and
\code{compare\_models.py} with the frozen protocol and manifest arguments regenerate the LLM arms
and the aggregation (Appendix~\ref{app:freeze}); classical arms run through the same
\code{NavigationEpisode} scorer. Raw prompts, outputs and traces are archived per attempt.
\item \textbf{Evaluate a new model.} Select a harness adapter (opencode, Codex CLI, Claude Code,
Qoder CLI) and a model identifier; the adapter layer resolves the executable, writes an isolated
per-run configuration that denies all tools except the navigation tools and the sandbox, and
accounts turns, tokens and provider cost. Runs default to a dry-run configuration preview; the
test split is refused outside a matching freeze manifest; metered inference requires explicit
budget authorization; episodes run sequentially under a free-memory gate; and only infrastructure
failures qualify for bounded retries.
\item \textbf{Declare new arms under new manifests.} A new evaluation arm (additional models,
worlds or conditions) is governed by its own manifest with protocol and source hashes, is labeled
with its own \code{run\_kind}, and is never pooled into the frozen 130-run evaluation; comparisons
against the frozen pilots are per-layout, on identical layouts and seeds. The frontier extension
arm (\S\ref{subsec:extension}) illustrates this workflow.
\item \textbf{Extend the worlds.} Worlds are produced by versioned generators with layout hashes;
new worlds or conditions require a new protocol version and freeze, so that no test result feeds
back into training, tuning or prompt development.
\end{enumerate}

\noindent Code, frozen manifests, prompts and run traces are available at
\url{https://dineshresearch.github.io/aerolab/}.

\end{document}